\documentclass[10pt,twocolumn,letterpaper]{article}
\usepackage[pagenumbers]{cvpr}
\usepackage[utf8]{inputenc}
\usepackage[T1]{fontenc}
\usepackage{microtype}
\usepackage{multirow}
\definecolor{tablebest}{RGB}{0,90,180}
\definecolor{tablesecond}{RGB}{0,120,70}

\graphicspath{{figures/}{sup/figures/}}

\newcommand{\vv}{\mathbf{v}}

\definecolor{cvprblue}{rgb}{0.21,0.49,0.74}
\usepackage[pagebackref,breaklinks,colorlinks,allcolors=cvprblue]{hyperref}

\def\confName{CVPR}
\def\confYear{2027}
\newcommand{\x}{\mathbf{x}}

\title{MITE: Mutual Information Tracking with Event Cameras}
\author{
David Dirnfeld \quad Xiangdong Xie \quad Erik Learned-Miller\\
University of Massachusetts Amherst\\
Amherst, MA 01003, USA\\
{\tt\small \{ddirnfeld, xxie, elearned\}@umass.edu}
}

\iftoggle{cvprfinal}{
    \hypersetup{
        pdftitle={\thetitle},
        pdfauthor={David Dirnfeld, Xiangdong Xie, Erik Learned-Miller}
    }
}{}

\begin{document}
\maketitle
\begin{abstract}
  Event cameras are neuromorphic vision devices whose popularity and applications are growing rapidly. Important capabilities include high speed response, low data bandwidth, and high dynamic range, making them ideal for many  downstream applications like SLAM and robot navigation. We present a new low-level event camera tracking algorithm, MITE, based on the mutual information between events in a short time window and the spatial brightness gradients of a target patch. We further introduce eMITE, an event-only variant that eliminates the need for intensity frames altogether. Our information theoretic analysis of MITE shows that our novel loss function is strictly more informative than the one used in a popular previous method. We set a new state-of-the-art in accuracy that far exceeds all non-deep learning algorithms, and even outperforms recent deep learning competitors. In addition to superior accuracy, it matches the speed of the fastest available methods. Finally, we provide extensive ablations demonstrating the factors that affect performance.
  \end{abstract}

\section{Introduction}
\begin{figure}
    \centering
    \includegraphics[width=1\linewidth]{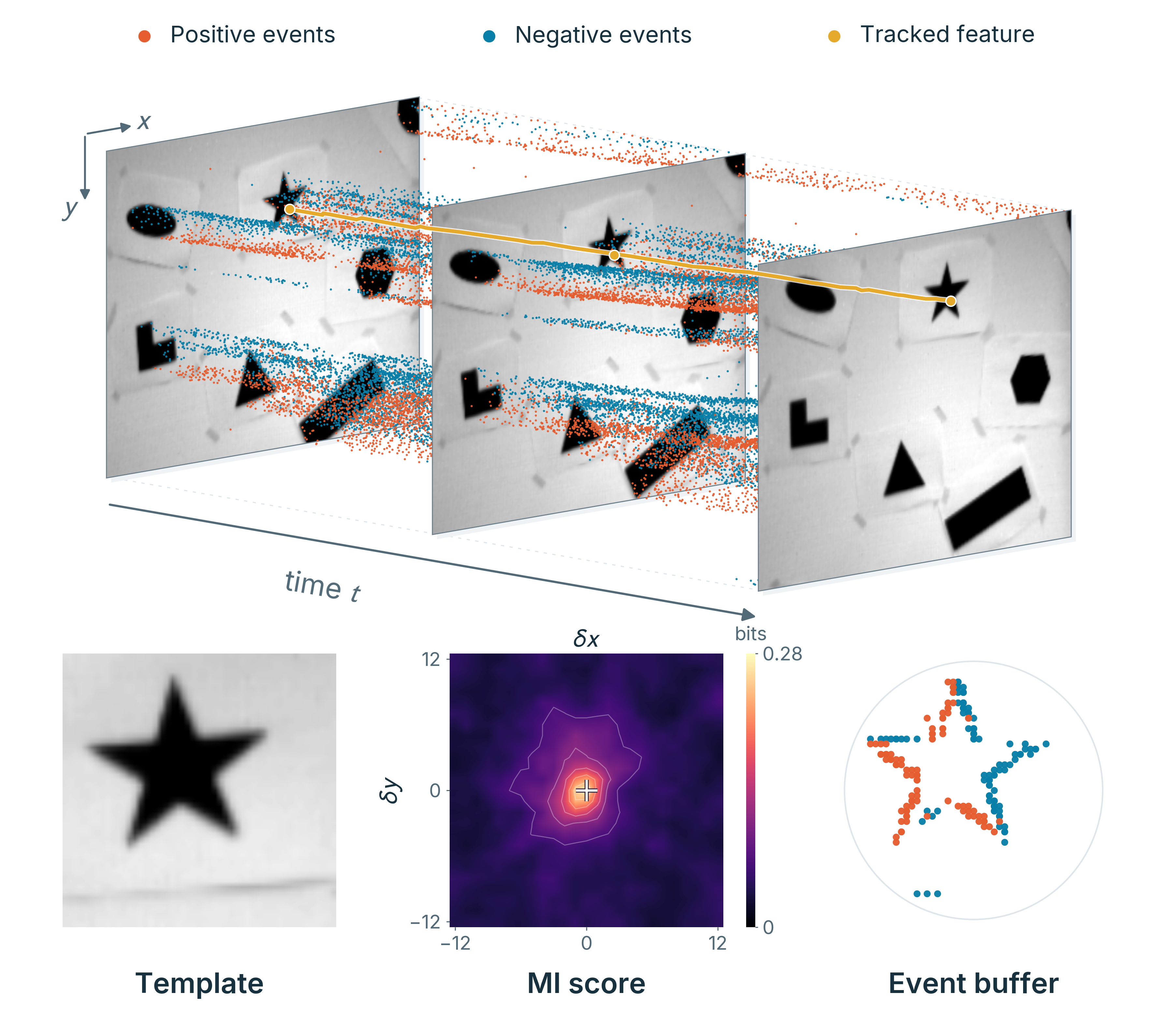}
    \caption{\textbf{Overview of MITE}. Top: A tracked feature through an asynchronous event stream, with positive and negative events shown in orange and blue and the estimated trajectory in yellow. The lower panels show the reference intensity template, the mutual-information (MI) landscape over candidate displacements ($\delta x$, $\delta y$), and the local event buffer. MITE estimates feature motion by maximizing MI between the template’s image gradients and the buffered events.}
    \label{fig:front_image}
\end{figure}
Over the past decade, event-based vision has seen a dramatic increase in research interest with applications in robotics \cite{HinesLENS2025, FischerRAL2022ICRA2023, zhong2025deepvisualodometrystereo}, super-resolution \cite{Zhang_2025, 10222922}, depth estimation \cite{Cai_2025_WACV}, neural radiance fields \cite{klenk2022nerf} and elsewhere. Unlike conventional cameras, which capture strong spatial resolution at fixed intervals, event cameras respond to the change in logarithmic intensity at individual pixels, providing high temporal resolution, low latency, and high dynamic range. These properties make event cameras especially attractive for feature detection and tracking under low light and fast motion. Therefore, improving event-based tracking is essential for many downstream tasks such as visual odometry, SLAM, and robotic navigation.

To this end, numerous event-based tracking algorithms have been proposed. Early approaches explored event-only tracking using probabilistic models and event clustering \cite{4041053,7989517}. However, with new sensor technologies such as the Dynamic and Active-pixel Vision Sensor (DAVIS) event camera \cite{6889103}, various methods have been proposed that combine events with conventional intensity frames, enabling the capture of both asynchronous events and grayscale images (these are known as {\em fusion} methods). More recently, deep learning-based methods \cite{Han_2025_ICCV} have been proposed that achieve high tracking accuracy.

Despite these advances, achieving high tracking accuracy while maintaining computational efficiency remains an important challenge. Although learning-based methods can achieve strong performance, their computational requirements may limit their usage when resources are limited, which is often the case in robotics. On the other hand, classical approaches (known as {\em low-level} or {\em learning free methods}) reduce computational demands, but until now have not matched deep learning methods in accuracy. One promising direction is to improve the  objective function used to align asynchronous events with intensity-based feature templates, thereby increasing tracking accuracy without introducing substantial computational overhead.

In this work, we introduce MITE (Mutual Information Tracking with Event Cameras), a fusion event-based feature tracking algorithm (see~\cref{fig:front_image}) that achieves comparable accuracy to state-of-the-art learning-based methods, yet retains the computational efficiency of classical approaches. Building on HASTE~\cite{alzugaray:BMVC20}, an efficient hypothesis-based tracker, we introduce a gradient-based mutual information (MI)  objective function that measures the statistical dependence between incoming events and local image gradients. Unlike conventional objectives, MI captures statistical dependencies without assuming a linear relationship between the compared modalities. As we show in \cref{sec:loss_information}, using MI as an objective function extracts strictly more information than HASTE. By incorporating event polarity and exploiting full gradient information (not just the magnitude), MITE improves tracking accuracy while maintaining efficient CPU-based operation. Extensive experiments demonstrate that MITE achieves competitive accuracy against learning-based approaches while operating substantially faster.
Our contributions include:
\begin{itemize}
    \item MITE, a state-of-the-art tracking algorithm that matches the accuracy of deep-learning algorithms and the speed of the fastest classical methods, presenting a major advance in the speed-vs.-accuracy trade-off.
    \item An algorithm eMITE, that uses events only (and no grayscale image), and is more accurate than all of the classical algorithms.
    \item An information-theoretic analysis of MITE versus alternatives, showing that MITE uses strictly more information.
    \item Extensive ablation studies investigating many implementation choices and issues.
\end{itemize}

\section{Related work}
\subsection{Tracking Event Data}
\textbf{Classical event-only tracking.}
Event only trackers operate on the event stream directly \cite{wang2024aeb, ikura2024rate, alzugaray:3DV19, alzugaray:BMVC20, ramesh2020etldeventbasedframeworkdynamic, 9268109} without the need of an intensity frame. \citet{alzugaray:3DV19} introduced a multi-hypothesis framework that tracks a continuously updating local feature patch and scores it against a fixed-size window of recent events. In subsequent work the authors introduced HASTE \cite{alzugaray:BMVC20} which improved the computational cost through incremental updates of the objective function. Both methods discard event polarity, which our approach incorporates into the matching objective.

Building on HASTE, RATE \cite{ikura2024rate} introduced a continuous tracking pipeline with event-based corner detection, automatic feature initialization, and spatial track management. More recently, SPEEDTrack \cite{Elms2026SPEEDTrack} combined motion-adaptive event slicing, corner detection, and Kalman-filter-based tracklets to achieve high throughput on embedded CPUs. Unlike patch-based trackers initialized at predefined locations, SPEEDTrack relies on automatic feature detection and does not support initialization from arbitrary benchmark locations. For this reason, we cannot compare against SPEEDTrack in our experiments.

\textbf{Classical event-frame fusion tracking.} Fusion based event trackers \cite{7605086, 7758089, Xu2024, pr10102081, FusionTracker} use strong spatial information from intensity frames with high temporal resolution from the event camera. EKLT \cite{gehrig2020eklt} initializes features from grayscale images and tracks them by aligning event predictions to image gradients. These methods benefit from the appearance information available in intensity images but require frames for feature initialization or template updates.

\textbf{Deep learning event-only tracking.}
Learning-based approaches replace handcrafted tracking objectives with learned feature representations. ETAP \cite{hamann2025etap} extends the tracking-any-point paradigm to event cameras, using global context and a feature-alignment objective. Other event-only approaches \cite{Han_2025_ICCV, shan2026sdtrackbaselineeventbasedtracking} use the asynchronous nature of event streams without relying on an intensity frame. Neural event-only methods have also been developed for object tracking \cite{Chen_2020, fu2023distractorawareeventbasedtracking, NEURIPS2022_31421b11}. SiamEvent \cite{chae2021siameventeventbasedobjecttracking} employs Siamese networks to learn edge-based target similarity, while EVtracker \cite{EVtracker} combines adaptive event-image reconstruction with Siamese feature extraction for long-term object tracking.

\textbf{Deep learning event-frame fusion tracking.}
Learning-based fusion methods incorporate grayscale frame information into neural feature-tracking \cite{Shen_2025_ICCV, liu2025tracking} and object tracking \cite{chen2024emoetrackerenvironmentalmoebasedtransformer, Sun_2025_CVPR, wang2023viseventreliableobjecttracking, zhang2021multidomaincollaborativefeaturerepresentation, zhang2024universal, zhu2024crsotcrossresolutionobjecttracking, zhu2023crossmodalorthogonalhighrankaugmentation, zhang2021objecttrackingjointlyexploiting, messikommer2023ddft} architectures, while \cite{Messikommer25tpami} supports both event-only and fusion tracking.
In contrast to these learning-based approaches, our method retains the lightweight multi-hypothesis formulation of HASTE while achieving the accuracy of deep learning-based tracking without requiring GPU hardware or large training datasets.

\subsection{Information-Theoretic Alignment}
The choice of objective function plays a key role in feature tracking accuracy. Classical frame-based tracking commonly uses sum-of-squared differences \cite{Lucas1981KLT} or correlation between a template and a current image which has also been applied to event cameras \cite{alzugaray:3DV19}. MI provides an alternative measure. \citet{Viola1997Alignment} and Maes et al. \cite{Maes1997MI} established MI as an effective criterion for image registration under different modalities, like medical MR and CT images, when images are not linearly correlated. \citet{Dame2009MITracking} subsequently applied it to RGB tracking and feature selection. MI has also been applied directly to event-camera LIDAR-event calibration \cite{Ta2023L2E}, but not for local event-based feature tracking.

Here, we develop a fast MI objective function for event-based patch tracking. We show how a superior objective function can improve feature-track accuracy while retaining the computational advantages of hypothesis-based tracking.

\section{Methods}
We address two versions of the patch tracking problem. In the first, event-only tracking, the only input is a rectangular patch location in event camera coordinates. In the second, fusion-tracking, the algorithm is provided with both a patch location and  a grayscale image of the patch.  We produce algorithms for both versions.

 Let the coordinates of a feature point in the event camera be denoted $\x$ and in the grayscale image camera coordinates as $\x'$. At initialization time, the coordinates of a feature point in the event camera and the grayscale image will be the same, that is, $\x=\x'$.

However, as the event camera moves, these coordinate systems diverge. That is, while the original image coordinates $\x'$ of a feature point remain constant, the coordinates $\x=\x(t)$ of that same feature point in the event camera at time $t$ diverge. That is, the event camera coordinates map to different places in the original grayscale image as time progresses.
The goal of tracking is, at each time $t$, to find a transformation $T_t$ such that for any pixel location $\x$ in event camera coordinates, $T_t(\x) = \x'$, the coordinates of the corresponding grayscale image point. We do this by considering a fixed set $\mathcal{D}$ of updates (see Section~\ref{sec:implementation}) to the current transformation $T_t$ to produce a new transformation
\begin{equation}
\label{eq:update}
T^*_{t+1} = \underset{\hat{T}\in \{T_t\circ D| D\in \mathcal{D}\}}{\arg \min} \; \mathcal{L}(\hat{T}|I,\mathcal{E} ),
\end{equation}
where $I$ is the input image, $\mathcal{E}$ is the set of observed events, and  $\circ$ denotes the composition of two transformations.

\subsection{Mutual information tracking with events (MITE)}
\label{sec:tracking}
The key to our algorithm is finding a transformation of the event camera coordinates which maximizes the MI between the image's two-valued brightness gradients and the recent events (both their location and polarity).
Our algorithm is initialized with a grayscale image $I$ of the patch to be tracked. As the event camera moves across the scene, the goal is to maintain a transformation $T$ that maps from the moving event camera frame back to the coordinates of the grayscale image. The algorithm maintains a circular buffer of $K$ recent events that  occurred in the currently estimated region of the tracked object. Each time a new event arrives in the tracked region, it replaces a previous event in the buffer.

Each time a new event arrives, we consider updating the current estimation of the patch position with one of a set of "transformation updates" according to Equation~\ref{eq:update}.
The set of possible transformation updates $\mathcal{D}$ consists of small changes to the position, rotation, or scale of the patch (see implementation details). Since one of the updates in the set $\mathcal{D}$ is the identity transformation, the algorithm can choose not to change the estimated position of the patch. This makes sense since events typically arrive much faster than the patch moves across the image. We now explain the MI objective.

\subsubsection{The mutual information objective}
Our loss function $\mathcal{L}$ is the negative of the MI between the gradients of the initial grayscale image patch and a representation of the events in the event buffer. Our goal is to maximize the MI (and so to minimize its negative). That is, we want to find the new patch position so that the gradients of the image patch are as "informative as possible" about the events in the event buffer.

The MI is computed by comparing a set of event features and a set of corresponding image gradient features. We define an event feature for each event in the event buffer, assigning that event feature its polarity ($1$ or $-1$). In addition, for every pixel position in the tracked patch that is not associated with a feature in the event buffer, we create an additional event feature with value 0. Let $\x_1,\x_2,...,\x_N$ be the event camera coordinates of each event feature. Then we define $h(\x_1), h(\x_2),...,h(\x_N)$ to be the event features taking values from $\mathcal{H}=\{-1,0,1\}$. Next, we define the corresponding gradients.

Let $g(\x')=[\frac{\partial I}{\partial x}/\frac{\partial I}{\partial y}]$ be the original image gradient at pixel $\x'$. Assuming $T$ represents the correct transformation between the current event camera coordinates and the original image patch coordinates, then $g(T(\x_1)),g(T(\x_2)),...,g(T(\x_N))$ indicate the grayscale gradients of the pixels corresponding to the sampled locations in the event camera. We use bilinear interpolation to calculate gradients at non-integer coordinates. For our main algorithm, we bin these gradients into $B$ discrete bins, identifying each gradient with its bin number from 1 to $B$. (See Section~\ref{sec:implementation} for more about the gradient binning.)

Because MI is a function of random variables, we need to interpret the event features and gradient bins as random variables. To do this, we introduce a random variable $X$ representing a random pixel position in the event camera's patch.
We then define the random variables  $H=h(X)$ and $G=g(T(X))$ to represent random samples of the events and gradients respectively.

We then form the joint probability distribution $P(G,H)$ by considering all possible pairs of gradient bins $G$ and event values $H$. Thus, for particular values $g$ and $h$ of the  discrete gradient bins and the event features, we have
\begin{equation*}
P(g,h) := \frac{1}{N}\sum_{i=1}^N {\mathcal{I}}[g(T(\x_i))=g, h(\x_i)=h],
\end{equation*}
where $\mathcal{I}$ is an indicator function and $N$ is the number of event features as defined above.

The MI (in bits) between $G$ and $H$ is then defined as
\begin{equation}
I(G;H) := \sum_{g\in \mathcal{G}} \sum_{h\in\mathcal{H}} P(g,h) \log_2 \frac{P(g,h)}{P(g)\cdot P(h)},
\end{equation}
where $P(g)$ and $P(h)$ are the marginals of $P(g,h)$, $\mathcal{G}=\{1,...,B\}$ is the set of gradient bins, and $\mathcal{H}=\{-1,0,1\}$ is the set of event feature values.

At each iteration, then, we seek the new position of the tracker, as embodied by the transformation function $T$ to maximize the MI according to Equation~\ref{eq:update}, where
we can now define
\begin{equation*}
   \mathcal{L}(\hat{T}|I,\mathcal{E}):= -I(G(\hat{T}(X)); H(X)).
\end{equation*}
That is, the new tracker position is the one that maximizes the MI between the events and the corresponding gradients.

\subsubsection{The data processing inequality and the loss of information}\label{sec:loss_information}
Of course, a natural question to ask is, "Why should the MI be a good objective function?" In our results section, we show that our algorithm not only has greater accuracy than  all of the low-level algorithms we compared against, it even surpasses the accuracy of deep learning algorithms that are many times slower. But this does not address the question of {\em why} our algorithm is doing better.
Below, we show that for the most accurate low-level event tracking algorithms, HASTE, the MI criterion extracts strictly more information, in an information theoretic sense, than HASTE's  loss function.

The so-called {\em data processing inequality} (DPI) is a central result in information theory~\cite{cover2006elements}. It states that in any Markov chain of random variables,\footnote{A Markov chain is a sequence $X\rightarrow Y\rightarrow Z$ such that $X$ provides no extra information about $Z$ given $Y$. That is, $P(Z|X,Y)=P(Z|Y).$ See~\cite{cover2006elements} for details.} the MI between the first variable and any subsequent variable can only stay equal or decrease along the chain. For example, let $X\rightarrow Y \rightarrow Z$ be a Markov chain. Then according to the DPI, we have that $I(X;Y)\geq I(X;Z)$. That is, if $Z$ represents {\em any function} of $Y$, then $Z$ must have less than or equal information about $X$ as $Y$ does. This powerful theorem states that processing random variables can only remove information, not add it. For the following analysis, we assume the typical analytic setting for event camera physics of constant scene brightness, smooth gradients, and small time intervals (see, e.g.,~\cite{Gallego_2022}).

Let $G=g(X)$ be a random image gradient and let $V_0:=\vv_0(X)$ be the image velocity at $X$ at time 0, while $V_t:=\vv_t(X)$ is the velocity vector at $X$ at time $t\neq 0$. We define $E_0=G\cdot V_0 dt$ that gives the change in brightness at time $0$ due to the velocity $V_0$ and a small time $dt$, and $E_t$ represents a change in brightness at time $t$ due to $V_t$.  Let $H(E)\in \{-1, 0, 1\}$ be the result of the event threshold function which produces either no event, a positive event, or a negative event depending upon whether the brightness change since the last event has exceeded the event threshold $C$ or $-C$. Then we define $H_0$ as the event feature of a random pixel at time $0$ and $H_t$ as the event feature of a random pixel at a later time $t$.
Finally, we consider two random variables $M_0=|H_0|$ and $M_t=|H_t|$ representing the magnitude (or absolute) value of the event features.

Assuming that the velocity $V_0$ is independent of the velocity $V_t$, then we have the following Markov chain:
\begin{equation*}
M_0 \leftarrow H_0 \leftarrow E_0 \leftarrow G \rightarrow E_t \rightarrow H_t \rightarrow M_t,
\end{equation*}
which expresses the statistical dependencies in these pipelines.
Such a Markov chain can be rewritten (see~\cite{cover2006elements}) as
\begin{equation}
\label{eq:Markov}
M_0\rightarrow H_0\rightarrow E_0 \rightarrow G \rightarrow E_t \rightarrow H_t \rightarrow M_t.
\end{equation}

Using this Markov chain, we can compare the informativeness of  quantities used in our MITE algorithm and the previous algorithm HASTE. In particular, we have that the mutual information in MITE is
\begin{eqnarray}
    I(G;H_t) &\geq& I(G; M_t) \\
    &\geq& I(M_0; M_t),
\end{eqnarray}
where the first inequality is a direct application of the DPI to Eq.~(\ref{eq:Markov}) and the second application reverses the Markov chain and then applies the DPI. Note that
$I(M_0; M_t)$ is the information that is shared between event magnitudes at initialization time and  event magnitudes at time $t$. Since $M_0$ and $M_t$ are the statistics compared in HASTE, it must use strictly less information about the relationship between the gradients and the events.  Importantly, this property does not guarantee that the optimum of the MITE mutual information will be superior to that of the HASTE algorithm, but it does show that MITE uses strictly more information in assessing each transformation update. As shown in our experiments, this results in large gains in performance.

\section{Implementation Details}
\label{sec:implementation}
\textbf{Set of transformations.}
Similar to \cite{alzugaray:3DV19}, we define a discrete set of transformation updates evaluated whenever a new event enters the currently estimated patch region:
\begin{equation*}
\mathcal{D} = \{\mathbf{0}, (\pm \delta x, 0, 0), (0, \pm \delta y, 0), (\pm \delta x, \pm \delta y, 0), (0, 0, \pm \delta \theta)\},
\end{equation*}
where $\mathbf{0}$ is the null hypothesis, $\delta x = \delta y = 1$ pixel, and $\delta\theta = 1$ degree.
The set consists of 11 transformations: a null hypothesis corresponding to no change, 8 translational shifts covering the neighboring pixel locations, and 2 rotational transformations.
The intuition is that the high temporal resolution of event cameras enables state updates to be local searches around the current state estimate. This is unlike conventional frame-based tracking, where a feature can undergo substantial displacement between consecutive frames.

\textbf{Event buffer.}
We maintain a buffer containing the 191 most recent events within the estimated feature region. The buffer size was selected empirically to balance tracking accuracy and computational efficiency. A smaller buffer provides fewer samples for estimating  MI, potentially reducing the reliability of the objective function. Conversely, a larger buffer increases computational cost and may retain stale events, particularly during periods of low event activity. We evaluate the effect of buffer size in our ablations.

\textbf{Patch size.}
The patch size is another important design choice affecting both tracking accuracy and computational cost. A patch that is too small may not contain enough discriminative information for reliable tracking, while a larger patch increases computational cost. HASTE~\cite{alzugaray:BMVC20} uses a $31 \times 31$ patch. We increase the patch size to $51 \times 51$, capturing more spatial information. We further study the effect of patch sizes on tracking in the ablations.

\textbf{2\% Bias.}
Sensor noise may cause one of the ten motion hypotheses to achieve a higher MI score than the null hypothesis, resulting in tracking jitter. To mitigate this effect, we introduce a 2\% bias in favor of the null hypothesis. Specifically, a non-null hypothesis is selected only if its MI score exceeds that of the null hypothesis by at least 2\%.

\textbf{Discretization of gradient.}
MITE relies on image gradients, which we estimate using a standard $3\times3$ Sobel operator. Computing MI directly from full-precision gradient values (using~\cite{kozachenko1987sample}) is computationally expensive. To enable real-time tracking, we quantize each gradient component into eight bins, yielding $8\times8=64$ discrete gradients.

\textbf{Optional scale.}
We  consider a variant of MITE that incorporates two scaling hypotheses of the gradient patch. Given the current scale $s$, these hypotheses evaluate $s e^{\delta_s}$ and $s e^{-\delta_s}$, where $\delta_s>0$. This extension allows us to model objects that change in size. We disable this by default.

\textbf{Alternative mutual information estimation.}
In addition to the main method of estimating the mutual information using binned gradient values, the supp.~mat.~describes an approach that treats the gradient random variable $G=g(T(X))$ as a continuous random vector and directly estimates $I(G,H)$ without any gradient binning  using~\cite{kozachenko1987sample}.

\section{Experiments}
\label{sec:experiments}

\subsection{Datasets}

We evaluate MITE on three publicly available event-camera datasets: the Event Camera dataset (EC)~\cite{Mueggler_2017}, the Event-aided Direct Sparse Odometry dataset (EDS)~\cite{eds_dataset}, and EVIMO2~\cite{burner2022evimo2}. In total, these datasets provide 15 sequences from which we extract 615 ground truth tracks as described below. We provide the distributions  of the tracks in the supplementary material.

\textbf{EC.} The EC dataset was recorded using a DAVIS240C, which combines asynchronous events and conventional grayscale images on the same $240\times180$ pixel array \cite{Mueggler_2017}. We evaluate on all 78 trajectories for which ground truth is provided by~\cite{messikommer2023ddft},  covering rotational, translational, and six-degree-of-freedom camera motion. The sequences include both textured scenes and simple shapes.

\textbf{EDS.} EDS provides color images from an FLIR camera of $640\times480$ resolution and events from a Prophesee Gen~3.1 sensor~\cite{eds_dataset}. We test on all four sequences for which ground truth trajectories are given by \cite{messikommer2023ddft}. For more information about the ground truth and how it was obtained, we refer the reader to the original work.

\textbf{EVIMO2.} Following \cite{hamann2025etap}, we evaluate on EVIMO2~\cite{burner2022evimo2} which includes independently moving rigid objects. We use its native $640\times480$ Samsung event camera data and the ground-truth trajectories provided by ETAP~\cite{hamann2025etap}. Across six sequences, we retain all 458 of the 1,249 candidate tracks for which images were provided to initialize fusion (frames + events) based trackers.

EC and EDS inputs are rectified using their calibrations, whereas EVIMO2 retains native Samsung coordinates. Every method is evaluated on the same initial point and reference patch for fusion trackers.

\subsection{Evaluation Metrics}
\label{sec:metrics}

Following prior event-based feature tracking~\cite{gehrig2020eklt,messikommer2023ddft,hamann2025etap}, we evaluate tracking performance using feature age and initialization rate. Feature age measures how long a predicted track follows the ground truth track. To compare predicted tracks with the ground truth, we linearly interpolate the predicted tracks at the ground-truth timestamps and measure the Euclidean distance. Tracking failure occurs when the Euclidean error exceeds a threshold $\tau$. We adopt the integer thresholds $\tau\in\{1,\ldots,31\}$ pixels of ~\cite{messikommer2023ddft}.

For a sequence containing $n$ ground-truth tracks, let $a_i(\tau)\in[0,1]$ denote the track duration until the distance exceeds $\tau$ of feature $i$, normalized by its full ground-truth lifetime. Each trajectory is evaluated until the first threshold violation or the end of its available prediction time. Missing predictions and trajectories with insufficient temporal overlap receive zero age.

Let $\mathcal{P}_{\tau}=\{i:a_i(\tau)>0\}$ denote the tracks with positive age. At each threshold, we compute
\begin{align}
 \mathrm{SFA}(\tau)&=\frac{100}{|\mathcal{P}_{\tau}|}
     \sum_{i\in\mathcal{P}_{\tau}}a_i(\tau),\label{eq:sfa-current}\\
 \mathrm{FA}(\tau)&=\frac{100}{n}\sum_{i=1}^{n}a_i(\tau),\label{eq:fa-current}\\
 \mathrm{IR}(\tau)&=\frac{100}{n}|\mathcal{P}_{\tau}|.\label{eq:ir-current}
\end{align}
SFA measures mean relative age among tracks with positive age only, while FA measures mean relative age over all ground-truth tracks. IR measures the percentage of tracks with positive age. Thus, SFA characterizes the duration of successfully initialized tracks, while FA also accounts for initialization failures. We prefer the FA measure, but include SFA due to its presence in previous work. Each metric is averaged independently over the 31 thresholds and then equally over the sequences in each dataset.

\subsection{Baselines}\label{sec:baselines}
We compare MITE against five classical tracking methods: AEB~\cite{wang2024aeb}, EKLT~\cite{gehrig2020eklt}, eTLD~\cite{ramesh2020etldeventbasedframeworkdynamic}, HASTE~\cite{alzugaray:BMVC20}, and RATE~\cite{ikura2024rate}, as well as two learning-based methods: DeepEVT~\cite{messikommer2023ddft} and ETAP~\cite{hamann2025etap}. For a consistent evaluation, all methods are initialized at the same feature locations and timestamps provided by each ground truth track's initial location and timestamp.

\textbf{Classical methods.}
HASTE and RATE are event-only feature trackers that construct and update their tracking templates directly from events. In the ablation study we investigate MITE in this domain. For HASTE, we use the default settings as described in the original paper. For RATE, we bypass feature detection to initialize the tracker with the provided feature locations.

EKLT tracks features by predicting brightness changes derived from an intensity image. We provide the image closest to the initialization time stamp, without supplying additional intensity frames during tracking.

AEB and eTLD are designed for blob and object tracking, respectively, and are adapted here for point tracking. AEB represents each target as a blob whose state is estimated using an extended Kalman filter. We initialize a single blob at each feature location and use its center as the tracked position. eTLD employs an online support-vector classifier to track an event-based region. We initialize a region around each feature, train the classifier using the initial events, and report the region's center. Neither method requires intensity images.

\textbf{Learning-based methods.}
DeepEVT uses an initial grayscale template and a recurrent neural network to predict feature displacements from incoming events. ETAP instead uses a transformer operating on event stacks to track queried points without requiring intensity images.

\textbf{Implementation and hardware.} We use publicly available implementations of all baseline trackers. MITE and the other classical methods are evaluated on an Intel Core i7-10875H CPU (8 cores, 16 threads) and 32 GiB of RAM. For the deep learning methods, DeepEVT and ETAP, we use a more powerful AMD Ryzen 9 5900X CPU (12 cores, 24 threads) and 32 GiB of RAM with an NVIDIA GeForce RTX 3090 GPU with 24 GiB of VRAM. Despite benefiting from GPU acceleration and a more powerful CPU, both deep learning methods achieve lower processing throughput than MITE.

\subsection{Tracking Results}
\begin{table*}[t]
    \centering
    \small
    \setlength{\tabcolsep}{4.8pt}
    \begingroup
\setlength{\aboverulesep}{0pt}
\setlength{\belowrulesep}{0pt}
\renewcommand{\arraystretch}{1.2}
\begin{tabular*}{\textwidth}{@{\extracolsep{\fill}}ll*{3}{rrr}|rrr@{}}
\toprule
& & \multicolumn{3}{c}{EC} & \multicolumn{3}{c}{EDS} & \multicolumn{3}{c|}{EVIMO2} & \multicolumn{3}{c}{Mean} \\
\cmidrule(lr){3-5}\cmidrule(lr){6-8}\cmidrule(lr){9-11}\cmidrule(lr){12-14}
Type & Method & FA & SFA & IR & FA & SFA & IR & FA & SFA & IR & FA & SFA & IR \\
\midrule
\multirow{2}{*}{\shortstack[l]{Deep\\learning}} & DeepEVT~\cite{messikommer2023ddft} & 65.45 & 66.56 & \textcolor{tablesecond}{\textbf{93.95}} & \textcolor{tablebest}{\textbf{48.63}} & \textcolor{tablebest}{\textbf{59.14}} & \textcolor{tablebest}{\textbf{72.58}} & 37.68 & 40.50 & 83.24 & 50.59 & 55.40 & 83.25 \\
 & ETAP~\cite{hamann2025etap} & 72.49 & 73.20 & 90.74 & \textcolor{tablesecond}{\textbf{38.85}} & 44.42 & 64.70 & \textcolor{tablebest}{\textbf{87.19}} & \textcolor{tablebest}{\textbf{87.74}} & 99.23 & \textcolor{tablesecond}{\textbf{66.18}} & \textcolor{tablesecond}{\textbf{68.45}} & 84.89 \\
\midrule
\multirow{9}{*}{Classical} & AEB~\cite{wang2024aeb} & 29.62 & 32.69 & 76.13 & 2.69 & 5.31 & 29.27 & 46.85 & 48.19 & 93.89 & 26.39 & 28.73 & 66.43 \\
 & EKLT~\cite{gehrig2020eklt} & 57.62 & 61.55 & 90.32 & 7.52 & 13.01 & 26.69 & 23.40 & 40.52 & 58.21 & 29.52 & 38.36 & 58.41 \\
 & eTLD~\cite{ramesh2020etldeventbasedframeworkdynamic} & 12.41 & 13.91 & 60.31 & 3.13 & 4.70 & 43.37 & 38.17 & 47.08 & 75.29 & 17.90 & 21.90 & 59.66 \\
 & HASTE~\cite{alzugaray:BMVC20} & 57.15 & 58.55 & 91.44 & 6.83 & 10.32 & 61.44 & 81.66 & 81.67 & \textcolor{tablebest}{\textbf{99.78}} & 48.55 & 50.18 & 84.22 \\
 & HASTE 51~\cite{alzugaray:BMVC20} & 60.73 & 63.59 & 88.24 & 7.38 & 9.71 & 62.62 & 81.95 & 81.96 & \textcolor{tablebest}{\textbf{99.78}} & 50.02 & 51.76 & 83.55 \\
 & RATE~\cite{ikura2024rate} & 57.16 & 58.95 & 91.97 & 2.12 & 3.35 & 51.59 & 77.78 & 79.37 & 98.00 & 45.69 & 47.22 & 80.52 \\
\cmidrule(lr){2-14}
 & \hyperref[sec:tracking]{\textbf{eMITE 256}} & 66.05 & 67.49 & 91.03 & 26.96 & 33.49 & \textcolor{tablesecond}{\textbf{72.29}} & 80.98 & 81.51 & 99.20 & 58.00 & 60.83 & \textcolor{tablesecond}{\textbf{87.51}} \\
 & \hyperref[sec:tracking]{\textbf{MITE 31}} & \textcolor{tablesecond}{\textbf{74.52}} & \textcolor{tablesecond}{\textbf{77.03}} & 91.97 & 17.99 & 26.84 & 62.49 & 85.05 & \textcolor{tablesecond}{\textbf{86.28}} & 98.51 & 59.19 & 63.38 & 84.32 \\
 & \hyperref[sec:tracking]{\textbf{MITE}} & \textcolor{tablebest}{\textbf{82.74}} & \textcolor{tablebest}{\textbf{83.52}} & \textcolor{tablebest}{\textbf{95.27}} & 37.43 & \textcolor{tablesecond}{\textbf{46.15}} & 68.71 & \textcolor{tablesecond}{\textbf{85.58}} & 85.62 & \textcolor{tablesecond}{\textbf{99.41}} & \textcolor{tablebest}{\textbf{68.58}} & \textcolor{tablebest}{\textbf{71.77}} & \textcolor{tablebest}{\textbf{87.80}} \\
\bottomrule
\end{tabular*}
\endgroup

    \caption{\textbf{Feature-tracking accuracy on EC, EDS, and EVIMO2.} FA and SFA denote relative feature ages, and IR denotes initialization rate. All metrics are averaged over localization thresholds of 1--31 pixels and sequences. The final column reports mean FA with equal weight for each of the three datasets. All methods use the same initial feature locations and timestamps. Higher values indicate better performance. \textcolor{tablebest}{Blue} and \textcolor{tablesecond}{green} indicate the best and second-best values in each column, respectively.}
    \label{tab:comparison}
\end{table*}

Table~\ref{tab:comparison} summarizes feature-tracking performance on the evaluated subsets of EC, EDS, and EVIMO2. MITE variants achieve the highest SFA and FA among the classical methods on all three datasets. {\bf Remarkably, on average, MITE outperforms all other methods, including the deep learning baselines, exceeding the next best by 3.6\%.}

On EC, MITE leads across all three metrics. In terms of FA, MITE exceeds ETAP, the strongest competing method, by 10.25 percentage points, and HASTE51, the strongest classical baseline, by 22.01 percentage points.

On EDS, MITE variants rank second in SFA and IR, and third in FA, behind DeepEVT and ETAP. Nevertheless, it outperforms all classical baselines in FA. DeepEVT
leads across all three metrics on this dataset.

On EVIMO2, MITE variants rank second to ETAP in both SFA and FA, trailing by only 1.61 percentage points on FA. Interestingly, HASTE achieves a slightly higher IR than MITE, despite having a lower FA, indicating that successful initialization does not necessarily translate into longer tracking duration.

\subsection{Real-Time Performance}
\label{sec:runtime}
\begin{figure}[t]
    \centering
    \includegraphics[width=.45\textwidth]{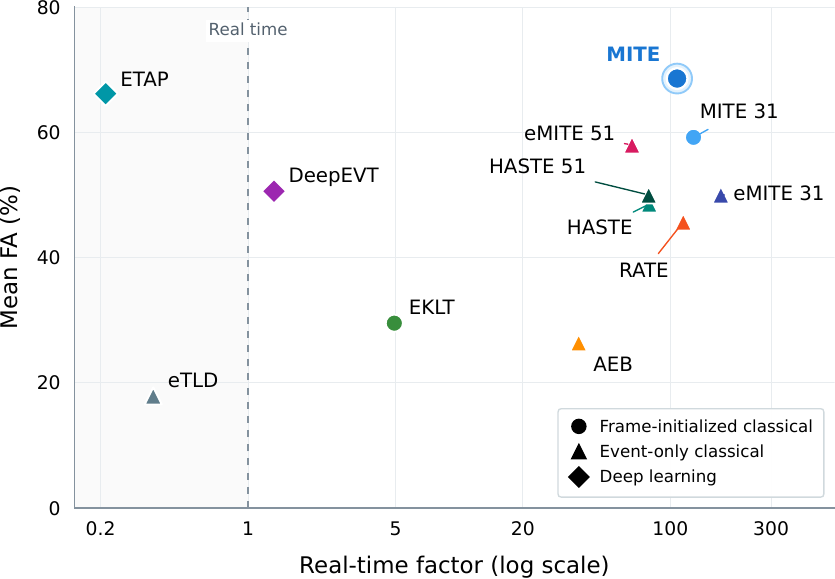}
    \caption{\textbf{Real-time vs accuracy.} The real-time factor shows the ratio between the length of the original data stream (elapsed time) and the processing time for that data stream. Any real-time method must have a real-time factor greater than 1. }
    \label{fig:rt}
\end{figure}
 Tracking failures can bias runtime measurements. Once a tracker loses a feature, its region of interest may receive fewer events, reducing computational cost and artificially increasing throughput. To ensure a fair comparison, we evaluate all methods over identical intervals during which they successfully track the same feature.

Since no feature was tracked for its entire ground-truth lifetime by every method, we select tracks based on their minimum relative feature age across methods, using a 15-pixel error threshold. Requiring a minimum of 50\% yields three tracks. For each track, we truncate the evaluation interval at the first tracking failure among all methods and rerun every method over the resulting common interval.

All events are preloaded into memory to exclude disk I/O from timing. We define the real-time factor (RTF) as
\begin{equation}
    \mathrm{RTF} = \frac{T_{\mathrm{stream}}}{T_{\mathrm{wall}}},
    \label{eq:realtimefactor}
\end{equation}
where $T_{\mathrm{stream}}$ is the duration of the event stream and $T_{\mathrm{wall}}$ is its processing time. An RTF greater than one indicates faster-than-real-time processing.\footnote{Of course, due to burstiness of data, an algorithm with a real-time factor greater than 1 can still fall behind the arrival of data. However, the real-time factor is an informative statistic representing the ability of an algorithm to keep up with the data stream in real-time.} We report the arithmetic mean RTF across the three tracks. MITE and classical baselines are evaluated on the CPU platform described above, while learning-based baselines use GPU execution. Thus, the measurements reflect each method's implementation and hardware configuration.

Figure~\ref{fig:rt} compares RTF on the selected intervals against dataset-averaged feature age (FA), computed over localization thresholds of 1--31 pixels on the full evaluation. MITE achieves the highest FA (68.58\%) with an RTF of 107.59. While RATE is faster (115.05) it is substantially less accurate (45.69\% FA). AEB, EKLT, and DeepEVT also operate faster than real time. In contrast, eTLD and ETAP operate below real time, although ETAP achieves a competitive FA of 66.18\%.

\subsection{Ablation studies}
By default, MITE uses the settings as described in \cref{sec:implementation}.

\begin{figure*}[!t]
    \centering
    \begin{minipage}[t]{0.32\textwidth}
        \centering
        \includegraphics[width=\linewidth]{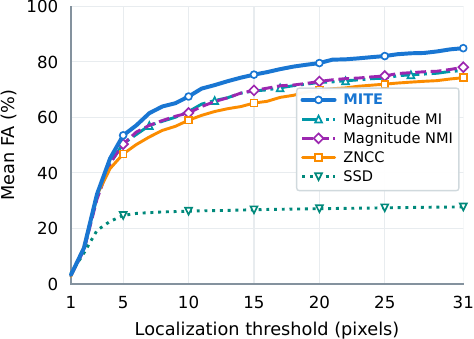}
        \caption{\textbf{Matching criterion.} Mean FA versus localization threshold, with equal dataset weights. Native MITE also differs from the alternatives in representation.}
        \label{fig:magnitude-objectives}
    \end{minipage}\hfill
    \begin{minipage}[t]{0.32\textwidth}
        \centering
        \includegraphics[width=\linewidth]{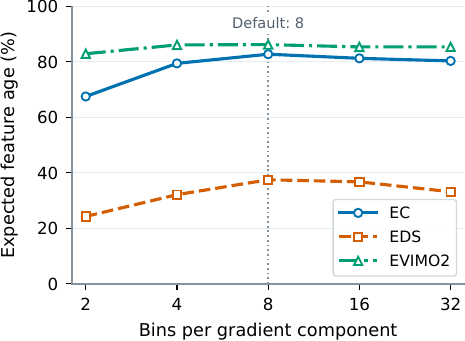}
        \caption{\textbf{Gradient discretization.} FA versus bins per gradient component. The dotted line marks the eight-bin default ($8\times8$ categories).}
        \label{fig:gradient-bins}
    \end{minipage}\hfill
    \begin{minipage}[t]{0.32\textwidth}
        \centering
        \includegraphics[width=\linewidth]{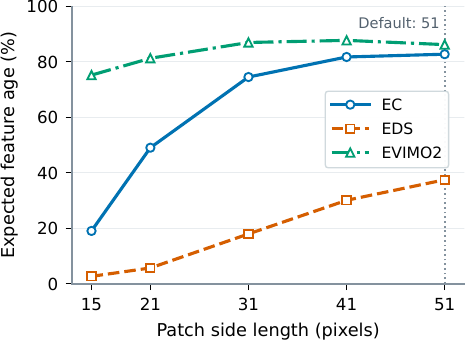}
        \caption{\textbf{Patch-size sensitivity.} Archived FA versus patch side length, averaged over 1--31 pixel thresholds. The dotted line marks the 51-pixel default.}
        \label{fig:patch-size}
    \end{minipage}
\end{figure*}

\textbf{Objective function.}
The choice of objective function plays a big role on tracking accuracy. MITE's original objective computes MI using image gradients. To enable a consistent comparison with magnitude-based objectives, we evaluate two baselines: gradient magnitude MI (magnitude MI) and gradient magnitude normalized MI (magnitude NMI). We then consider two additional objectives: zero-mean normalized cross-correlation (ZNCC) and sum of squared differences (SSD). All four alternatives share eight gradient-magnitude bins and binary event occupancy. Figure~\ref{fig:magnitude-objectives} reports FA versus localization threshold, averaging sequences equally within each dataset and then weighting EC, EDS, and EVIMO2 equally. MITE achieves 68.58\% FA, compared to 63.13\% for magnitude NMI, the strongest magnitude-based alternative.

\textbf{Discretization of gradient histogram.}
Our method depends on the distribution of gradients in the tracked patch. Here we show that our results are relatively insensitive to bin size provided that the discretization retains enough data. Figure~\ref{fig:gradient-bins} varies the number of bins $B$ per  gradient component, giving $B^2$ gradient categories. Using eight bins achieves the highest FA on all three datasets: 82.74\% on EC, 37.43\% on EDS, and 85.58\% on EVIMO2. Using two bins reduces FA substantially on EC and EDS; increasing the count beyond eight provides no meaningful improvements.

\textbf{Patch size.}
Figure~\ref{fig:patch-size} varies the square patch side length from 15 to 51 pixels while keeping the other tracking parameters fixed. Larger patches improve feature age (FA) on EC and EDS, reaching 82.74\% and 37.43\%, respectively, at the $51\times51$ reference size. EVIMO2 peaks at $41\times41$ pixels 87.73\%, compared to FA of 85.58\% at $51\times51$, showing that the largest tested patch is not optimal for every dataset.

\begin{table}[t]
    \centering
    \small
    \setlength{\tabcolsep}{2.3pt}
    \scalebox{0.9}{%
        \begin{tabular*}{\columnwidth}{@{\extracolsep{\fill}}clrrrr@{}}
            \toprule
            & Method & EC & EDS & EVIMO2 & Mean \\
            \midrule
            \multirow{6}{*}{\rotatebox[origin=c]{90}{$51\times51$}}
             & MITE & \textbf{82.7} & \textbf{37.4} & \textbf{85.6} & \textbf{68.6} \\
             & HASTE 51 & 60.7 & 7.4 & 81.9 & 50.0 \\
             & eMITE 256 & 66.1 & 27.0 & 81.0 & 58.0 \\
             & eMITE 512 & 67.4 & 24.9 & 81.4 & 57.9 \\
             & eMITE 1,024 & 62.3 & 21.6 & 80.1 & 54.7 \\
             & eMITE 2,048 & 51.9 & 15.7 & 76.5 & 48.1 \\
            \midrule
            \multirow{6}{*}{\rotatebox[origin=c]{90}{$31\times31$}}
             & MITE 31 & 74.5 & 18.0 & 85.1 & 59.2 \\
             & HASTE 31 & 57.2 & 6.8 & 81.7 & 48.5 \\
             & eMITE 256 & 58.0 & 9.6 & 82.4 & 50.0 \\
             & eMITE 512 & 53.3 & 8.3 & 78.7 & 46.8 \\
             & eMITE 1,024 & 42.5 & 4.9 & 74.1 & 40.5 \\
             & eMITE 2,048 & 24.6 & 3.0 & 56.1 & 27.9 \\
            \bottomrule
        \end{tabular*}%
    }
    \caption{\textbf{Fusion versus event-only tracking.}
    FA for frame-initialized MITE, event-only eMITE, and HASTE.
    The eMITE suffix gives the number of events used for initialization.
    Vertical labels give the reference patch size. FA scores are given for each dataset while Mean weights the three datasets equally.}
    \label{tab:fusion-event-only}
\end{table}

\begin{figure}[t]
    \centering
    \includegraphics[width=\linewidth]{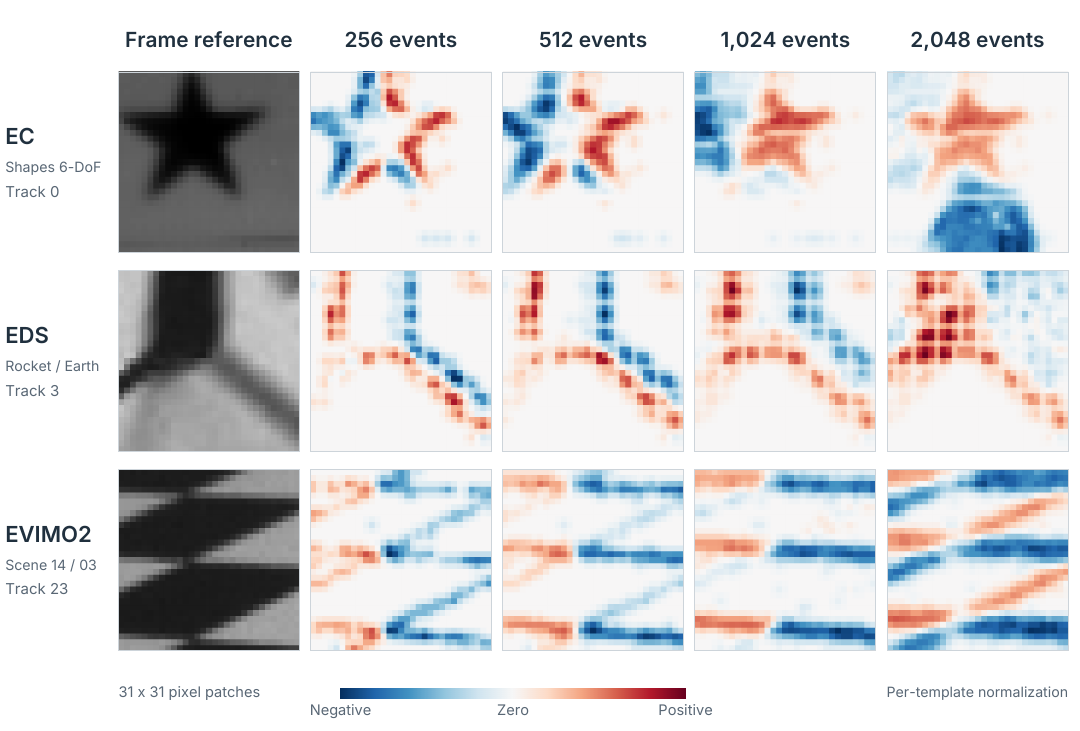}
    \caption{\textbf{Frame and event-only reference examples.} Rows show EC, EDS, and EVIMO2. Columns compare the intensity-frame patch with signed event accumulations from 256 to 2,048 events. Red and blue distinguish opposite event polarities.}
    \label{fig:event-reference-examples}
\end{figure}

\textbf{Fusion versus event-only.}
MITE is initialized using gradients extracted from an image frame. We investigate an alternative, event-only initialization strategy, referred to as {\em eMITE}. For each feature location, we accumulate signed events into a local event image, smooth the resulting image, and compute its Sobel gradients to obtain the reference patch. Figure~\ref{fig:event-reference-examples} illustrates the resulting reference representations. We evaluate event-count windows of 256--2,048 events using patch sizes of $31\times31$ and $51\times51$ pixels. The remainder of the tracking pipeline is unchanged.

Table~\ref{tab:fusion-event-only} compares MITE, eMITE, and HASTE. With a patch size of $51\times51$, eMITE 256 outperforms HASTE by 8 percentage points. Similarly, with a $31\times31$ patch, eMITE 256 improves HASTE by 1.5 percentage points. Interestingly, increasing the patch size from $31\times31$ to $51\times51$ yields a larger improvement for eMITE than for HASTE (8 percentage points versus 1.5 percentage points). Nevertheless, gradient-based MITE substantially outperforms eMITE, which is unsurprising since it has access to more information. Finally, increasing the event template size beyond 256 events appears to negatively affect tracking performance.

\section{Conclusions}
In this work, we introduced MITE, a novel fusion-based event feature tracker that achieves the computational efficiency of classical hypothesis-based methods and the accuracy of recent deep learning approaches. By incorporating spatial image gradients at initialization, MITE achieves accurate, long-duration feature tracking using only subsequent events. We theoretically demonstrate that our mutual-information-based objective retains strictly more information than another algorithm's objective. Extensive experiments across multiple benchmarks validate our theoretical findings, demonstrating that MITE achieves competitive or superior tracking accuracy while maintaining real-time performance on a single CPU core.

{
    \small
    \bibliographystyle{ieeenat_fullname}
    \bibliography{main}

@inproceedings{alzugaray:BMVC20,
  author = {I. {Alzugaray} and M. {Chli}},
  title = {{HASTE:} {M}ulti-Hypothesis Asynchronous Speeded-up Tracking of Events},
  booktitle = {31st British Machine Vision Conference 2020, {BMVC} 2020},
  year = {2020},
  publisher = {{BMVA} Press},
  url = {https://www.bmvc2020-conference.com/assets/papers/0744.pdf},
}

@article{gehrig2020eklt,
  author = {Daniel Gehrig and Henri Rebecq and Guillermo Gallego and Davide Scaramuzza},
  title = {{EKLT}: Asynchronous Photometric Feature Tracking Using Events and Frames},
  journal = {International Journal of Computer Vision},
  year = {2020},
  volume = {128},
  pages = {601--618},
  doi = {10.1007/s11263-019-01209-w},
}

@inproceedings{ikura2024rate,
  author = {Ikura, Mikihiro and Gentil, Cedric Le and Müller, Marcus G. and Schuler, Florian and Yamashita, Atsushi and Stürzl, Wolfgang},
  title = {{RATE}: Real-time Asynchronous Feature Tracking with Event Cameras},
  booktitle = {2024 IEEE/RSJ International Conference on Intelligent Robots and Systems (IROS)},
  year = {2024},
  volume = {},
  number = {},
  pages = {11662-11669},
  doi = {10.1109/IROS58592.2024.10802050},
  url = {https://elib.dlr.de/210500/},
}

@article{wang2024aeb,
  author = {Wang, Ziwei and Molloy, Timothy and van Goor, Pieter and Mahony, Robert},
  title = {Asynchronous Blob Tracker for Event Cameras},
  journal = {IEEE Transactions on Robotics},
  year = {2024},
  volume = {40},
  pages = {4750–4767},
  publisher = {Institute of Electrical and Electronics Engineers (IEEE)},
  doi = {10.1109/tro.2024.3454410},
  url = {http://dx.doi.org/10.1109/TRO.2024.3454410},
  issn = {1941-0468},
}

@article{ramesh2020etldeventbasedframeworkdynamic,
  author = {Ramesh, Bharath and Zhang, Shihao and Yang, Hong and Ussa, Andres and Ong, Matthew and Orchard, Garrick and Xiang, Cheng},
  title = {{e-TLD}: Event-Based Framework for Dynamic Object Tracking},
  journal = {IEEE Transactions on Circuits and Systems for Video Technology},
  year = {2020},
  month = {12},
  volume = {31},
  pages = {3996-4006},
  doi = {10.1109/TCSVT.2020.3044287},
  url = {https://arxiv.org/abs/2009.00855},
}

@inproceedings{messikommer2023ddft,
  author = {Messikommer, Nico and Fang, Carter and Gehrig, Mathias and Scaramuzza, Davide},
  title = {Data-Driven Feature Tracking for Event Cameras},
  booktitle = {Proceedings of the IEEE/CVF Conference on Computer Vision and Pattern Recognition (CVPR)},
  year = {2023},
  month = {June},
  pages = {5642-5651},
  url = {https://openaccess.thecvf.com/content/CVPR2023/html/Messikommer_Data-Driven_Feature_Tracking_for_Event_Cameras_CVPR_2023_paper.html},
}

@inproceedings{hamann2025etap,
  author = {Friedhelm Hamann and Daniel Gehrig and Filbert Febryanto and Kostas Daniilidis and Guillermo Gallego},
  title = {{ETAP}: Event-based Tracking of Any Point},
  booktitle = {IEEE/CVF Conference on Computer Vision and Pattern Recognition},
  year = {2025},
  pages = {27186--27196},
  url = {https://openaccess.thecvf.com/content/CVPR2025/html/Hamann_ETAP_Event-based_Tracking_of_Any_Point_CVPR_2025_paper.html},
}

@article{Mueggler_2017,
  author = {Mueggler, Elias and Rebecq, Henri and Gallego, Guillermo and Delbruck, Tobi and Scaramuzza, Davide},
  title = {The event-camera dataset and simulator: Event-based data for pose estimation, visual odometry, and {SLAM}},
  journal = {The International Journal of Robotics Research},
  year = {2017},
  month = {February},
  volume = {36},
  number = {2},
  pages = {142–149},
  publisher = {SAGE Publications},
  doi = {10.1177/0278364917691115},
  url = {http://dx.doi.org/10.1177/0278364917691115},
  issn = {1741-3176},
}

@inproceedings{eds_dataset,
  author = {Hidalgo-Carrió, Javier and Gallego, Guillermo and Scaramuzza, Davide},
  title = {Event-aided Direct Sparse Odometry},
  booktitle = {2022 IEEE/CVF Conference on Computer Vision and Pattern Recognition (CVPR)},
  year = {2022},
  volume = {},
  number = {},
  pages = {5771-5780},
  doi = {10.1109/CVPR52688.2022.00569},
  url = {https://openaccess.thecvf.com/content/CVPR2022/html/Hidalgo-Carrio_Event-Aided_Direct_Sparse_Odometry_CVPR_2022_paper.html},
}

@misc{burner2022evimo2,
  author = {Levi Burner and Anton Mitrokhin and Cornelia Ferm{\"u}ller and Yiannis Aloimonos},
  title = {{EVIMO2}: An Event Camera Dataset for Motion Segmentation, Optical Flow, Structure from Motion, and Visual Inertial Odometry in Indoor Scenes with Monocular or Stereo Algorithms},
  year = {2022},
  url = {https://arxiv.org/abs/2205.03467},
  howpublished = {arXiv:2205.03467},
}

@inbook{eklt,
  author = {Gehrig, Daniel and Rebecq, Henri and Gallego, Guillermo and Scaramuzza, Davide},
  title = {Asynchronous, Photometric Feature Tracking Using Events and Frames},
  booktitle = {Computer Vision – ECCV 2018},
  year = {2018},
  pages = {766–781},
  publisher = {Springer International Publishing},
  doi = {10.1007/978-3-030-01258-8_46},
  url = {http://dx.doi.org/10.1007/978-3-030-01258-8_46},
  isbn = {9783030012588},
  issn = {1611-3349},
}

@article{Viola1997Alignment,
  author = {Paul A. Viola and William M. {Wells}},
  title = {Alignment by Maximization of Mutual Information},
  journal = {International Journal of Computer Vision},
  year = {1997},
  volume = {24},
  number = {2},
  pages = {137--154},
  publisher = {Kluwer Academic Publishers},
  doi = {10.1023/A:1007958904918},
  url = {https://link.springer.com/article/10.1023/A:1007958904918},
}

@book{cover2006elements,
  author = {Cover, Thomas M. and Thomas, Joy A.},
  title = {Elements of Information Theory},
  year = {2006},
  publisher = {Wiley-Interscience},
  address = {Hoboken, N.J.},
  edition = {2nd},
  isbn = {978-0-471-24195-9},
}

@inproceedings{FusionTracker,
  author = {Dong, Yan and Zhang, Tao},
  title = {Standard and Event Cameras Fusion for Feature Tracking},
  booktitle = {Proceedings of the 2021 International Conference on Machine Vision and Applications},
  year = {2021},
  pages = {55–60},
  publisher = {Association for Computing Machinery},
  doi = {10.1145/3459066.3459075},
  url = {https://doi.org/10.1145/3459066.3459075},
  address = {New York, NY, USA},
  isbn = {9781450389556},
  location = {Singapore, Singapore},
  numpages = {6},
  series = {ICMVA '21},
}

@inproceedings{zhang2021objecttrackingjointlyexploiting,
  author = {Zhang, Jiqing and Yang, Xin and Fu, Yingkai and Wei, Xiaopeng and Yin, Baocai and Dong, Bo},
  title = {Object Tracking by Jointly Exploiting Frame and Event Domain},
  booktitle = {2021 IEEE/CVF International Conference on Computer Vision (ICCV)},
  year = {2021},
  volume = {},
  number = {},
  pages = {13023-13032},
  doi = {10.1109/ICCV48922.2021.01280},
}

@article{9268109,
  author = {Zhu, Qingpeng and Triesch, Jochen and Shi, Bertram E.},
  title = {An Event-by-Event Approach for Velocity Estimation and Object Tracking With an Active Event Camera},
  journal = {IEEE Journal on Emerging and Selected Topics in Circuits and Systems},
  year = {2020},
  volume = {10},
  number = {4},
  pages = {557-566},
  doi = {10.1109/JETCAS.2020.3040329},
}

@inproceedings{alzugaray:3DV19,
  author = {I. {Alzugaray} and M. {Chli}},
  title = {Asynchronous Multi-Hypothesis Tracking of Features with Event Cameras},
  booktitle = {2019 International Conference on 3D Vision (3DV)},
  year = {2019},
  pages = {269-278},
  doi = {10.1109/3DV.2019.00038},
}

@article{zhu2024crsotcrossresolutionobjecttracking,
  author = {Zhu, Yabin and Wang, Xiao and Li, Chenglong and Jiang, Bo and Zhu, Lin and Huang, Zhixiang and Tian, Yonghong and Tang, Jin},
  title = {{CRSOT}: Cross-Resolution Object Tracking Using Unaligned Frame and Event Cameras},
  journal = {IEEE Transactions on Multimedia},
  year = {2025},
  volume = {27},
  number = {},
  pages = {6529-6542},
  doi = {10.1109/TMM.2025.3586135},
}

@article{zhang2021multidomaincollaborativefeaturerepresentation,
  author = {Jiqing Zhang and
Kai Zhao and
Bo Dong and
Yingkai Fu and
Yuxin Wang and
Xin Yang and
Baocai Yin},
  title = {Multi-domain collaborative feature representation for robust visual
object tracking},
  journal = {Vis. Comput.},
  year = {2021},
  volume = {37},
  number = {9-11},
  pages = {2671--2683},
  doi = {10.1007/S00371-021-02237-9},
  url = {https://doi.org/10.1007/s00371-021-02237-9},
  bibsource = {dblp computer science bibliography, https://dblp.org},
}

@article{wang2023viseventreliableobjecttracking,
  author = {Wang, Xiao and Li, Jianing and Zhu, Lin and Zhang, Zhipeng and Chen, Zhe and Li, Xin and Wang, Yaowei and Tian, Yonghong and Wu, Feng},
  title = {{VisEvent}: Reliable Object Tracking via Collaboration of Frame and Event Flows},
  journal = {IEEE Transactions on Cybernetics},
  year = {2024},
  volume = {54},
  number = {3},
  pages = {1997-2010},
  doi = {10.1109/TCYB.2023.3318601},
}

@inproceedings{zhu2023crossmodalorthogonalhighrankaugmentation,
  author = {Zhu, Zhiyu and Hou, Junhui and Wu, Dapeng Oliver},
  title = {Cross-Modal Orthogonal High-Rank Augmentation for {RGB}-Event Transformer-Trackers},
  booktitle = {Proceedings of the IEEE/CVF International Conference on Computer Vision (ICCV)},
  year = {2023},
  month = {October},
}

@article{zhang2024universal,
  author = {Zhang, Jiqing and Dong, Bo and Fu, Yingkai and Wang, Yuanchen and Wei, Xiaopeng and Yin, Baocai and Yang, Xin},
  title = {A Universal Event-Based Plug-In Module for Visual Object Tracking in Degraded Conditions},
  journal = {International Journal of Computer Vision},
  year = {2024},
  volume = {132},
  number = {5},
  pages = {1857--1879},
  publisher = {Springer},
}

@article{chen2024emoetrackerenvironmentalmoebasedtransformer,
  author = {Chen, Yucheng and Wang, Lin},
  title = {e{M}o{E}-{T}racker: Environmental {MoE}-Based Transformer for Robust Event-Guided Object Tracking},
  journal = {IEEE Robotics and Automation Letters},
  year = {2025},
  volume = {10},
  number = {2},
  pages = {1393-1400},
  doi = {10.1109/LRA.2024.3518305},
}

@inproceedings{Sun_2025_CVPR,
  author = {Sun, Chuanyu and Zhang, Jiqing and Wang, Yang and Ge, Huilin and Xia, Qianchen and Yin, Baocai and Yang, Xin},
  title = {Exploring Historical Information for {RGBE} Visual Tracking with Mamba},
  booktitle = {Proceedings of the IEEE/CVF Conference on Computer Vision and Pattern Recognition (CVPR)},
  year = {2025},
  month = {June},
  pages = {6500-6509},
}

@article{6889103,
  author = {Brandli, Christian and Berner, Raphael and Yang, Minhao and Liu, Shih-Chii and Delbruck, Tobi},
  title = {A 240 × 180 130 {dB} 3 µs Latency Global Shutter Spatiotemporal Vision Sensor},
  journal = {IEEE Journal of Solid-State Circuits},
  year = {2014},
  volume = {49},
  number = {10},
  pages = {2333-2341},
  doi = {10.1109/JSSC.2014.2342715},
}

@article{Chen_2020,
  author = {Chen, Haosheng and Suter, David and Wu, Qiangqiang and Wang, Hanzi},
  title = {End-to-End Learning of Object Motion Estimation from Retinal Events for Event-Based Object Tracking},
  journal = {Proceedings of the AAAI Conference on Artificial Intelligence},
  year = {2020},
  month = {April},
  volume = {34},
  number = {07},
  pages = {10534–10541},
  publisher = {Association for the Advancement of Artificial Intelligence (AAAI)},
  doi = {10.1609/aaai.v34i07.6625},
  url = {http://dx.doi.org/10.1609/aaai.v34i07.6625},
  issn = {2159-5399},
}

@misc{chae2021siameventeventbasedobjecttracking,
  author = {Yujeong Chae and Lin Wang and Kuk-Jin Yoon},
  title = {{ SiamEvent}: Event-based Object Tracking via Edge-aware Similarity Learning with Siamese Networks},
  year = {2021},
  url = {https://arxiv.org/abs/2109.13456},
  archiveprefix = {arXiv},
  eprint = {2109.13456},
  primaryclass = {cs.CV},
  
}

@inproceedings{NEURIPS2022_31421b11,
  author = {Zhu, Zhiyu and Hou, Junhui and Lyu, Xianqiang},
  title = {Learning Graph-embedded Key-event Back-tracing for Object Tracking in Event
Clouds},
  booktitle = {Advances in Neural Information Processing Systems},
  year = {2022},
  volume = {35},
  pages = {7462--7476},
  publisher = {Curran Associates, Inc.},
  doi = {10.52202/068431-0542},
  url = {https://proceedings.neurips.cc/paper_files/paper/2022/file
31421b112e5f7faf4fc577b74e45dab2-Paper-Conference.pdf},
  editor = {S. Koyejo and S. Mohamed and A. Agarwal and D. Belgrave and K. Cho and A. Oh},
}

@article{EVtracker,
  author = {Zhang, Shixiong and Wang, Wenmin and Li, Honglei and Zhang, Shenyong},
  title = {{EVtracker: A}n Event-Driven Spatiotemporal Method for Dynamic Object Tracking},
  journal = {Sensors},
  year = {2022},
  month = {08},
  volume = {22},
  pages = {6090},
  doi = {10.3390/s22166090},
}

@article{fu2023distractorawareeventbasedtracking,
  author = {Fu, Yingkai and Li, Meng and Liu, Wenxi and Wang, Yuanchen and Zhang, Jiqing and Yin, Baocai and Wei, Xiaopeng and Yang, Xin},
  title = {Distractor-Aware Event-Based Tracking},
  journal = {IEEE Transactions on Image Processing},
  year = {2023},
  volume = {32},
  number = {},
  pages = {6129-6141},
  doi = {10.1109/TIP.2023.3326683},
}

@misc{shan2026sdtrackbaselineeventbasedtracking,
author    = {Shan, Yimeng and Ren, Zhenbang and Wu, Haodi and Wei, Wenjie and Zhu, Rui-Jie and Wang, Shuai and Zhang, Dehao and Xiao, Yichen and Zhang, Jieyuan and Shi, Kexin and Wang, Jingzhinan and Eshraghian, Jason K. and Qu, Haicheng and Zhang, Malu},
    title     = {{SDTrack}: A Baseline for Event-based Tracking via Spiking Neural Networks},
    booktitle = {Proceedings of the IEEE/CVF Conference on Computer Vision and Pattern Recognition (CVPR)},
    month     = {June},
    year      = {2026},
    pages     = {36245-36254}
}

@inproceedings{7758089,
  author = {Kueng, Beat and Mueggler, Elias and Gallego, Guillermo and Scaramuzza, Davide},
  title = {Low-latency visual odometry using event-based feature tracks},
  booktitle = {2016 IEEE/RSJ International Conference on Intelligent Robots and Systems (IROS)},
  year = {2016},
  volume = {},
  number = {},
  pages = {16-23},
  doi = {10.1109/IROS.2016.7758089},
}

@article{kozachenko1987sample,
  title={Sample Estimate of the Entropy of a Random Vector},
  author={Kozachenko, L. F. and Leonenko, N. N.},
  journal={Problems of Information Transmission},
  volume={23},
  number={2},
  pages={95--101},
  year={1987}
}

@article{Gallego_2022,
  author = {Gallego, Guillermo and Delbrück, Tobi and Orchard, Garrick and Bartolozzi, Chiara and Taba, Brian and Censi, Andrea and Leutenegger, Stefan and Davison, Andrew J. and Conradt, Jörg and Daniilidis, Kostas and Scaramuzza, Davide},
  title = {Event-Based Vision: A Survey},
  journal = {IEEE Transactions on Pattern Analysis and Machine Intelligence},
  year = {2022},
  volume = {44},
  number = {1},
  pages = {154--180},
  doi = {10.1109/TPAMI.2020.3008413},
}

@article{Zhang_2025,
  author = {Zhang, Pei and Zhu, Shuo and Wang, Chutian and Zhao, Yaping and Lam, Edmund Y.},
  title = {Neuromorphic Imaging With Super-Resolution},
  journal = {IEEE Transactions on Circuits and Systems for Video Technology},
  year = {2025},
  month = {February},
  volume = {35},
  number = {2},
  pages = {1715–1727},
  publisher = {Institute of Electrical and Electronics Engineers (IEEE)},
  doi = {10.1109/tcsvt.2024.3482436},
  url = {http://dx.doi.org/10.1109/TCSVT.2024.3482436},
  issn = {1558-2205},
}

@inproceedings{10222922,
  author = {Kai, Dachun and Zhang, Yueyi and Sun, Xiaoyan},
  title = {Video Super-Resolution Via Event-Driven Temporal Alignment},
  booktitle = {2023 IEEE International Conference on Image Processing (ICIP)},
  year = {2023},
  volume = {},
  number = {},
  pages = {2950-2954},
  doi = {10.1109/ICIP49359.2023.10222922},
}

@inproceedings{Cai_2025_WACV,
  author = {Cai, Nan and Bideau, Pia},
  title = {Active Event Alignment for Monocular Distance Estimation},
  booktitle = {Proceedings of the Winter Conference on Applications of Computer Vision (WACV)},
  year = {2025},
  month = {February},
  pages = {2464-2473},
}

@article{klenk2022nerf,
  author = {Klenk, Simon and Koestler, Lukas and Scaramuzza, Davide and Cremers, Daniel},
  title = {E-{N}e{RF}: Neural Radiance Fields From a Moving Event Camera},
  journal = {IEEE Robotics and Automation Letters},
  year = {2023},
  volume = {8},
  number = {3},
  pages = {1587-1594},
  doi = {10.1109/LRA.2023.3240646},
}

@article{HinesLENS2025,
  author = {Adam D. Hines  and Michael Milford  and Tobias Fischer },
  title = {A compact neuromorphic system for ultra–energy-efficient, on-device robot localization},
  journal = {Science Robotics},
  year = {2025},
  volume = {10},
  number = {103},
  pages = {eads3968},
  doi = {10.1126/scirobotics.ads3968},
  url = {https://www.science.org/doi/abs/10.1126/scirobotics.ads3968},
}

@article{FischerRAL2022ICRA2023,
  author = {Tobias Fischer and Michael Milford},
  title = {How Many Events do You Need? {E}vent-based Visual Place Recognition Using Sparse But Varying Pixels},
  journal = {IEEE Robotics and Automation Letters},
  year = {2022},
  volume = {7},
  number = {4},
  pages = {12275--12282},
  doi = {10.1109/LRA.2022.3216226},
}

@article{zhong2025deepvisualodometrystereo,
  author = {Zhong, Sheng and Niu, Junkai and Zhou, Yi},
  title = {Deep Visual Odometry for Stereo Event Cameras},
  journal = {IEEE Robotics and Automation Letters},
  year = {2025},
  volume = {10},
  number = {11},
  pages = {11078-11085},
  doi = {10.1109/LRA.2025.3609095},
}

@inproceedings{Elms2026SPEEDTrack,
  author = {Elms, Ethan and Latif, Yasir and Chin, Tat-Jun},
  title = {High-Throughput Event-Based Feature Detection and Tracking on an Embedded {CPU}},
  booktitle = {European Conference on Computer Vision (ECCV)},
  year = {2026},
  url = {https://0thane.github.io/SPEEDTrack/},
}

@article{Messikommer25tpami,
  author = {Messikommer, Nico and Fang, Carter and Gehrig, Mathias and Cioffi, Giovanni and Scaramuzza, Davide},
  title = {Data-Driven Feature Tracking for Event Cameras With and Without Frames},
  journal = {IEEE Transactions on Pattern Analysis and Machine Intelligence},
  year = {2025},
  doi = {10.1109/TPAMI.2025.3536016},
  url = {https://rpg.ifi.uzh.ch/docs/Arxiv24_Messikommer.pdf},
}

@inproceedings{Shen_2025_ICCV,
  author = {Shen, Yichen and Li, Yijin and Chen, Shuo and Li, Guanglin and Huang, Zhaoyang and Bao, Hujun and Cui, Zhaopeng and Zhang, Guofeng},
  title = {{BlinkTrack}: Feature Tracking over 80 {FPS} via Events and Images},
  booktitle = {Proceedings of the IEEE/CVF International Conference on Computer Vision (ICCV)},
  year = {2025},
  month = {October},
  pages = {9298--9308},
  url = {https://openaccess.thecvf.com/content/ICCV2025/html/Shen_BlinkTrack_Feature_Tracking_over_80_FPS_via_Events_and_Images_ICCV_2025_paper.html},
}

@inproceedings{liu2025tracking,
  author = {Liu, Jiaxiong and Wang, Bo and Tan, Zhen and Zhang, Jinpu and Shen, Hui and Hu, Dewen},
  title = {Tracking Any Point with Frame-Event Fusion Network at High Frame Rate},
  booktitle = {2025 IEEE/RSJ International Conference on Intelligent Robots and Systems (IROS)},
  year = {2025},
  pages = {18834--18840},
  doi = {10.1109/IROS60139.2025.11247196},
  url = {https://ieeexplore.ieee.org/document/11247196/},
}

@inproceedings{Lucas1981KLT,
  author = {Lucas, Bruce D. and Kanade, Takeo},
  title = {An Iterative Image Registration Technique with an Application to Stereo Vision},
  booktitle = {Proceedings of the 7th International Joint Conference on Artificial Intelligence (IJCAI)},
  year = {1981},
  volume = {2},
  pages = {674--679},
  url = {https://publications.ri.cmu.edu/an-iterative-image-registration-technique-with-an-application-to-stereo-vision-ijcai},
}

@article{Maes1997MI,
  author = {Maes, Frederik and Collignon, Andr{\'e} and Vandermeulen, Dirk and Marchal, Guy and Suetens, Paul},
  title = {Multimodality Image Registration by Maximization of Mutual Information},
  journal = {IEEE Transactions on Medical Imaging},
  year = {1997},
  volume = {16},
  number = {2},
  pages = {187--198},
  doi = {10.1109/42.563664},
  url = {https://doi.org/10.1109/42.563664},
}

@inproceedings{Dame2009MITracking,
  author = {Dame, Amaury and Marchand, Eric},
  title = {Optimal Detection and Tracking of Feature Points using Mutual Information},
  booktitle = {2009 16th IEEE International Conference on Image Processing (ICIP)},
  year = {2009},
  url = {https://www.robots.ox.ac.uk/~adame/pdfs/2009_icip_dame.pdf},
}

@inproceedings{Ta2023L2E,
  author = {Ta, Kevin and Bruggemann, David and Br{\"o}dermann, Tim and Sakaridis, Christos and Van Gool, Luc},
  title = {{L2E}: Lasers to Events for {6-DoF} Extrinsic Calibration of Lidars and Event Cameras},
  booktitle = {2023 IEEE International Conference on Robotics and Automation (ICRA)},
  year = {2023},
  url = {https://arxiv.org/abs/2207.01009},
}

@INPROCEEDINGS{7605086,
  author={Tedaldi, David and Gallego, Guillermo and Mueggler, Elias and Scaramuzza, Davide},
  booktitle={2016 Second International Conference on Event-based Control, Communication, and Signal Processing (EBCCSP)}, 
  title={Feature detection and tracking with the dynamic and active-pixel vision sensor ({DAVIS})}, 
  year={2016},
  volume={},
  number={},
  pages={1-7},
  doi={10.1109/EBCCSP.2016.7605086}}

@Article{Xu2024,
author={Xu, Haidong
and Yu, Shumei
and Jin, Shizhao
and Sun, Rongchuan
and Chen, Guodong
and Sun, Lining},
title={Enhancing robustness in asynchronous feature tracking for event cameras through fusing frame steams},
journal={Complex {\&} Intelligent Systems},
year={2024},
month={Oct},
day={01},
volume={10},
number={5},
pages={6885-6899},
issn={2198-6053},
doi={10.1007/s40747-024-01513-0},
url={https://doi.org/10.1007/s40747-024-01513-0}
}

@Article{pr10102081,
AUTHOR = {Gao, Xiang and Xue, Hanjun and Liu, Xinghua},
TITLE = {Contrast Maximization-Based Feature Tracking for Visual Odometry with an Event Camera},
JOURNAL = {Processes},
VOLUME = {10},
YEAR = {2022},
NUMBER = {10},
ARTICLE-NUMBER = {2081},
URL = {https://www.mdpi.com/2227-9717/10/10/2081},
ISSN = {2227-9717},
DOI = {10.3390/pr10102081}
}

@INPROCEEDINGS{4041053,
  author={Litzenberger, M. and Posch, C. and Bauer, D. and Belbachir, A.N. and Schon, P. and Kohn, B. and Garn, H.},
  booktitle={2006 IEEE 12th Digital Signal Processing Workshop \& 4th IEEE Signal Processing Education Workshop}, 
  title={Embedded Vision System for Real-Time Object Tracking using an Asynchronous Transient Vision Sensor}, 
  year={2006},
  volume={},
  number={},
  pages={173-178},
  doi={10.1109/DSPWS.2006.265448}}

@INPROCEEDINGS{7989517,
  author={Zhu, Alex Zihao and Atanasov, Nikolay and Daniilidis, Kostas},
  booktitle={2017 IEEE International Conference on Robotics and Automation (ICRA)}, 
  title={Event-based feature tracking with probabilistic data association}, 
  year={2017},
  volume={},
  number={},
  pages={4465-4470},
  doi={10.1109/ICRA.2017.7989517}}

@InProceedings{Han_2025_ICCV,
    author    = {Han, Han and Zhai, Wei and Cao, Yang and Li, Bin and Zha, Zheng-jun},
    title     = {{MATE}: Motion-Augmented Temporal Consistency for Event-based Point Tracking},
    booktitle = {Proceedings of the IEEE/CVF International Conference on Computer Vision (ICCV)},
    month     = {October},
    year      = {2025},
    pages     = {8340-8349}
}
}

\clearpage
\maketitlesupplementary

\setcounter{section}{0}
\setcounter{figure}{0}
\setcounter{table}{0}
\setcounter{equation}{0}
\renewcommand{\thesection}{S\arabic{section}}
\renewcommand{\thefigure}{S\arabic{figure}}
\renewcommand{\thetable}{S\arabic{table}}
\renewcommand{\theequation}{S\arabic{equation}}
\renewcommand{\theHsection}{\thesection}
\renewcommand{\theHfigure}{\thefigure}
\renewcommand{\theHtable}{\thetable}
\renewcommand{\theHequation}{\theequation}

\begin{abstract}
    This supplementary material provides further details on MITE and additional experimental results. We explain the gradient binning rules, how mutual information is updated as events arrive, and an alternative estimator using full-precision gradients. We examine the effects of Sobel filter size, the 2\% update gate, scale changes, and event-buffer size. We also summarize the datasets and track counts, report accuracy across distance thresholds, and show how individual tracking errors change over time.
\end{abstract}

\section{Gradient Binning Strategies}
\label{sec:supp-binning}

In this section we compare the gradient bin spacing and assignment rules while retaining the three-valued event feature
$H\in\{-1,0,1\}$. We maintain  all the default settings, and only vary the bin groupings.

\paragraph{Default uniform bins.}
We apply the Sobel filter to estimate the horizontal and vertical image gradients, $g_x$ and $g_y$, and the quantizer floors its input and clips it to the integer range $[-255,256]$. By default, each component is assigned to one of eight equal-width
bins, which gives $8\times8=64$ possible gradient bins. For a gradient component $t$, its bin number $q(t)$ is defined as:
\begin{align}
    \tilde t &= \min(256,\max(-255, \lfloor t \rfloor)), \nonumber\\
    q(t) &= \left\lfloor\frac{\tilde t+255}{64}\right\rfloor,
    \label{eq:supp-uniform-bins}
\end{align}
This gives seven interior boundaries at $-191,-127,-63,1,65,129,193$. Each bin contains 64 integers, including the last bin from 193 through 256. Boundary ties enter the higher-index bin and zero has component index 3.

\begin{figure*}[t]
    \centering
    \includegraphics[width=\textwidth]{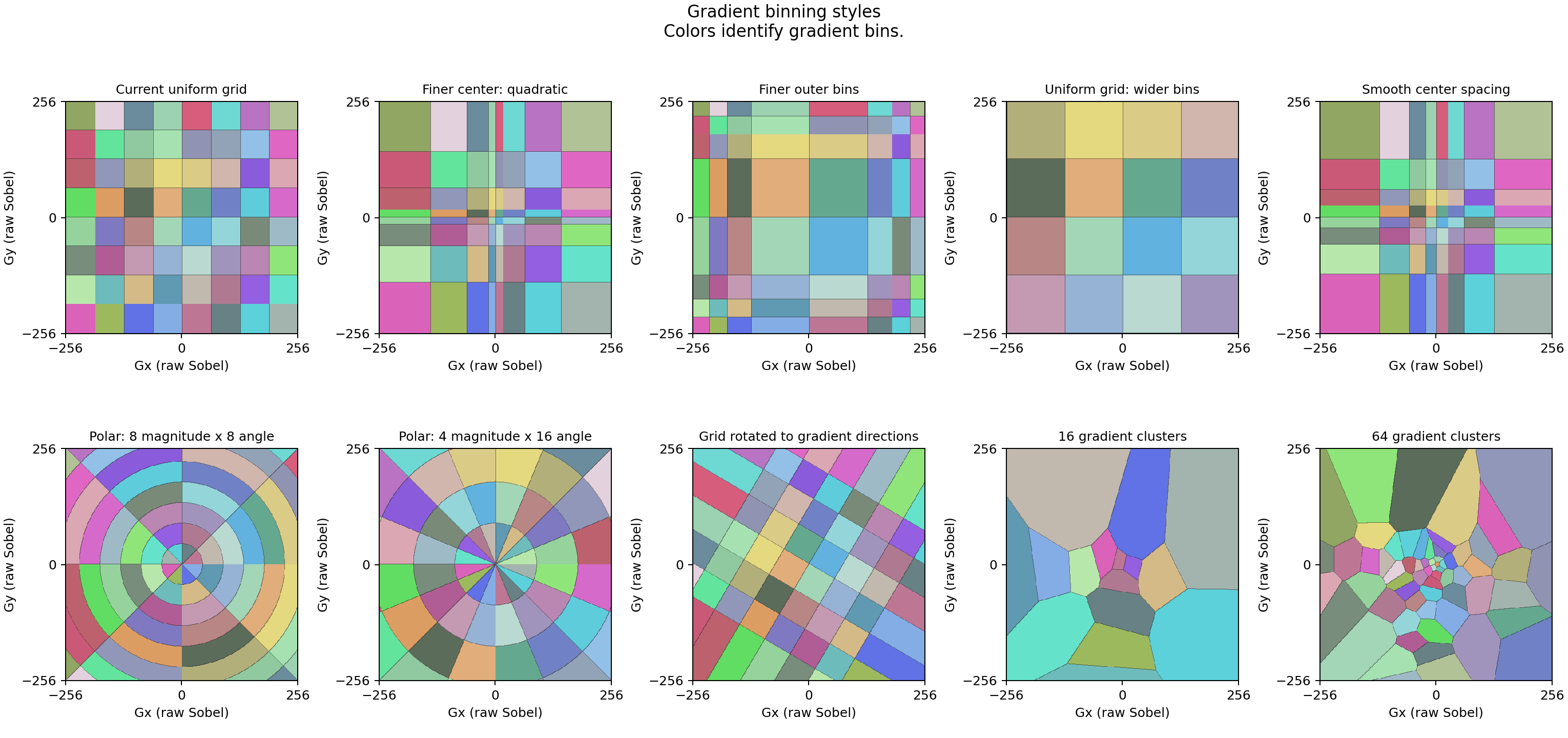}
    \caption{\textbf{Gradient binning styles.} Ten representative partitions from the 29-strategy
    comparison. Top row: uniform Cartesian, quadratic spacing, finer outer bins, a coarser $4\times4$ uniform grid, and smooth center spacing. Bottom row: two polar allocations, a rotated Cartesian grid,
    and irregular 16- and 64-cluster partitions. Colors identify gradient categories. Adaptive examples
    use the first reference of EC boxes\_rotation track 1, without event labels or ground truth.}
    \label{fig:supp-binning-styles}
\end{figure*}

\paragraph{Nonuniform Cartesian bins.}
We vary bin spacing while retaining eight bins per component. For a power $p>0$, the interior boundaries are
\begin{equation}
    \mathcal{E}_p=\{1\}\cup
    \left\{1\pm256\left(\frac{k}{4}\right)^p:k=1,2,3\right\},
    \label{eq:supp-power-bins}
\end{equation}
where $k$ indexes the three boundary pairs and $p\in\{0.5, 0.595, 0.707, 0.841, 1.000,  1.189, 1.414, 1.682, 2.000\}$.
The central boundary is the cut after four default bins, at $-255+4\times64=1$. Uniform spacing in \cref{eq:supp-uniform-bins} is obtained at $p=1$; $p>1$ gives finer central bins, and $p<1$ finer outer bins. Quadratic spacing ($p=2$) uses boundaries $-143,-63,-15,1,17,65,145$, narrowing the central integer
intervals from $[-63,0]$ and $[1,64]$ to $[-15,0]$ and $[1,16]$ while retaining 8 bins per component.
The rotated Cartesian grid (\cref{fig:supp-binning-styles}) bins the gradient components along a rotated pair of axes.

\paragraph{Polar bins.}
Polar quantization bins magnitude and direction separately and uses the radial band and angular sector together as one gradient label. We compute $r=\sqrt{\tilde g_x^2+\tilde g_y^2}$ and
$\theta=\operatorname{atan2}(\tilde g_y,\tilde g_x)$. For uniform radial boundaries we set $r_j=256\sqrt{2}\,j/B_r$, for $j=1,\ldots,B_r-1$, and $B_\theta$ equal angular intervals cover $[-\pi,\pi)$. \cref{fig:supp-binning-styles} shows $8\times8$ and $4\times16$ allocations, both with 64 categories.

\paragraph{Irregular gradient clusters.}
The last two panels in \cref{fig:supp-binning-styles} show the superpixel-like partitions obtained by fitting 16 or 64 $k$-means centers
to the initial reference gradient vectors. A sampled gradient is assigned to its nearest center:
\begin{equation}
    G=\underset{j\in\{1,\ldots,K\}}{\arg\min}\;
    \left\|\operatorname{trunc}(\mathbf{g})-\mathbf{c}_j\right\|_2^2.
    \label{eq:supp-cluster-bins}
\end{equation}
The resulting cells partition gradient space rather than spatial image coordinates.
Unlike the component-wise and polar grids, their boundaries follow the reference gradient distribution.

\paragraph{Offline comparison.}
The offline study evaluates 29 quantizers on six selected tracks. For each track, we take four non-overlapping groups of 191 events in a circular patch of radius $r=25$ resulting in 1,961 pixels centered at the region of interest. Every pixel records a positive event, a negative event, or no event.
For each track, we hold out one buffer and use the other three to estimate the probabilities of the three event states within each gradient bin. We add a pseudocount of 0.5 per state so that all estimated probabilities are positive. For a test buffer with $N=1{,}961$ pixels, the cross-entropy (CE) is
\[
    \mathrm{CE}=-\frac{1}{N}\sum_{i=1}^{N}\log_2 \widehat{P}(e_i\mid g_i),
\]
where $\widehat{P}(e_i\mid g_i)$ is the fitted probability of pixel $i$'s observed event state $e_i$ given its gradient bin $g_i$. Lower CE means better prediction, in bits per pixel. We hold out each of the four buffers once and average the four scores.
For forward CE, we estimate probabilities from the first buffer and use them to predict the states in buffers 2--4.
Table~\ref{tab:supp-binning-diagnostics} also reports localization error for each binning rule. Keeping the events unchanged, we test 225 template positions arranged on a $15\times15$ grid. We select the position with the highest mutual information and measure its
distance from the known correct position.

\begin{table*}[t]
    \centering
    \small
    \setlength{\tabcolsep}{7pt}
    \begin{tabular}{lrrrrr}
        \toprule
        Strategy & Categories & $H(H\mid G)$ & Held-out CE & Forward CE & Peak error \\
        & & (bits) & (bits) & (bits) & (pixels) \\
        \midrule
        Uniform Cartesian & 64 & 0.3111 & 0.3570 & 0.3864 & 2.832 \\
        Quadratic Cartesian & 64 & 0.2966 & 0.3485 & 0.3876 & 2.803 \\
        Polar $8\times8$ & 64 & 0.2997 & 0.3526 & 0.3975 & 2.858 \\
        Polar $4\times16$ & 64 & 0.3081 & 0.3588 & 0.4023 & 2.798 \\
        16 gradient clusters & 16 & 0.3088 & 0.3501 & 0.3845 & 2.772 \\
        64 gradient clusters & 64 & 0.2743 & 0.3505 & 0.3882 & 2.849 \\
        \bottomrule
    \end{tabular}
    \caption{\textbf{Binning diagnostics on six selected tracks and 24 frozen buffers.}
    Conditional entropy measures fit to the observed buffers. Held-out cross-entropy (CE)
    predicts one buffer from the other three; forward CE predicts the later three from the first.
    Peak error compares the highest-MI frozen-buffer translation with ground truth.
    Lower is better in all metric columns. The 16-cluster variant uses a smaller alphabet.}
    \label{tab:supp-binning-diagnostics}
\end{table*}

\paragraph{Interpreting the alternative partitions.}
Fitted conditional entropy measures how predictable event states are within gradient bins on the observed buffers. Uniform $8\times8$ polar bins reduce held-out-buffer cross-entropy from 0.3570 to 0.3526 bits, but
increase forward cross-entropy from 0.3864 to 0.3975 bits; $4\times16$ polar bins increase it further
to 0.4023 bits. The 64-cluster partition lowers fitted conditional entropy from 0.3111 to 0.2743 bits
(11.8\%), yet its forward cross-entropy and peak error are slightly higher than the uniform Cartesian
values: 0.3882 versus 0.3864 bits and 2.849 versus 2.832 pixels.
The 16-cluster partition improves forward cross-entropy to 0.3845 bits and peak error to 2.772 pixels,
but uses a smaller alphabet. Neither cluster variant has full-tracking validation here.
Overall, lower fitted entropy does not consistently improve later-buffer prediction or localization;
the small gains on six selected tracks do not establish a tracking-accuracy advantage.

\begin{table}[t]
    \centering
    \small
    \setlength{\tabcolsep}{4pt}
    \begin{tabular}{lrrrr}
        \toprule
        Strategy & EC & EDS & EVIMO2 & Mean \\
        \midrule
        Cartesian, uniform & 82.74 & 37.43 & 85.58 & 68.58 \\
        Cartesian, quadratic & 82.76 & 38.97 & 84.93 & 68.89 \\
        Polar, uniform & 82.23 & 38.25 & 85.60 & 68.69 \\
        Polar, quadratic & 82.42 & 34.61 & 85.07 & 67.36 \\
        \bottomrule
    \end{tabular}
    \caption{\textbf{Binning-style tracking comparison.} FA (\%) over thresholds
    1--31 pixels on 15 sequences and 615 tracks. All strategies use 64 categories:
    eight bins per Cartesian component or eight magnitude bins and eight angular sectors.
    Mean weights the three datasets equally. Results come from full tracking runs.}
    \label{tab:supp-binning-styles}
\end{table}

\paragraph{Full tracking and default choice.}
Table~\ref{tab:supp-binning-styles} reports full-tracking feature age (FA) on all 15 sequences and 615 tracks, with
the common $51\times51$ patch, 191-event buffer, Sobel gradients, rigid search, and 2\% update bias.
Scores use the main paper's coverage protocol and average thresholds 1--31 pixels, sequences within
datasets, and datasets equally.

Quadratic Cartesian bins achieve the highest overall FA: 68.89\%, compared with 68.58\% for the uniform Cartesian default. However, they improve only seven sequences and worsen the other eight. FA increases by 1.54 percentage points on EDS but decreases by 0.66 points on EVIMO2. Uniform polar bins reach 68.69\% overall FA, but reduce EC FA
from 82.74\% to 82.23\%. They give the best overall result among the nine polar spacings tested. Quadratic polar bins perform worse, reaching 67.36\% overall FA.

We keep uniform Cartesian bins as the default because the alternatives offer small gains that are inconsistent across
sequences and datasets. Cluster-based bins were tested only on saved event buffers; they have no full-tracking results here.

\section{Incremental Updates of Mutual Information}
\label{sec:supp-partial-update}

MITE updates the mutual information (MI) after each admitted event by modifying only the
affected histogram counts. This incremental update evaluates the same objective as a full histogram
evaluation, up to floating-point rounding while enabling real-time performance.

\paragraph{Counts and maintained sums.}
Fix one candidate transformation and its support of $N$ scoring pixels. Each pixel contributes one
gradient label $G(u)$ and one buffered event state $H(u)\in\{-1,0,1\}$.
The event state is the polarity of the latest retained event at that pixel, or zero if none remains.
Thus, $N$ counts pixels, including empty ones, rather than individual event records in the first-in, first-out (FIFO) event buffer.
The default circular support contains 1,961 pixels within a $51\times51$ patch, even though the buffer
holds only 191 events.

Let $n_{g,h}$ be the number of pixels with labels $(g,h)$, with marginals
$n_g=\sum_h n_{g,h}$ and $n_h=\sum_g n_{g,h}$. Define $f(c)=c\log_2 c$ for $c>0$ and $f(0)=0$, and maintain
\begin{align}
    S_{GH} &= \sum_{g,h}f(n_{g,h}), \nonumber\\
    S_G &= \sum_g f(n_g), \qquad S_H=\sum_h f(n_h).
    \label{eq:supp-partial-sums}
\end{align}
Substituting probabilities $p=n/N$ into the MI definition and grouping the marginal terms gives
\begin{equation}
    I(G;H)=\log_2 N+\frac{S_{GH}-S_G-S_H}{N}.
    \label{eq:supp-partial-mi}
\end{equation}
While the candidate transformation and support remain fixed, event arrivals and removals leave $N$
and the gradient marginal unchanged. Consequently, $S_G$ can be reused.

\paragraph{Updating a changed pixel.}
Suppose a pixel with gradient label $g$ changes event state from $a$ to $b$, where $a\ne b$.
Only two joint counts and two event-marginal counts change:
\begin{equation}
    \begin{aligned}
        n_{g,a}&\leftarrow n_{g,a}-1, & n_{g,b}&\leftarrow n_{g,b}+1,\\
        n_a&\leftarrow n_a-1, & n_b&\leftarrow n_b+1.
    \end{aligned}
    \label{eq:supp-partial-counts}
\end{equation}
For any count changing from $c$ to $c+\delta$, update its associated sum by
\begin{equation}
    S\leftarrow S-f(c)+f(c+\delta).
    \label{eq:supp-partial-sum-update}
\end{equation}
The resulting score change is
\begin{equation}
    \Delta I=\frac{\Delta S_{GH}-\Delta S_H}{N}.
    \label{eq:supp-partial-delta}
\end{equation}
The changing event marginal is fully accounted for through $\Delta S_H$.
Although it changes the denominator of many terms in the original MI sum, those contributions combine
into one marginal term per event state. MITE precomputes $f(0),\ldots,f(N)$, so each count adjustment
uses table lookups and arithmetic without evaluating another logarithm.

\paragraph{FIFO replacement and repeated events.}
For each candidate, MITE first removes the outgoing event's contribution and then inserts the new
event. Per-pixel positive and negative counts support these removals. A pixel becomes empty only when
no retained event remains there. If its event state stays unchanged, as when another positive event
arrives at an already positive pixel, its MI histogram needs no modification.

\begin{table}[t]
    \centering
    \small
    \setlength{\tabcolsep}{5pt}
    \begin{tabular}{crrrr}
        \toprule
        Gradient & $h=-1$ & $h=0$ & $h=+1$ & Total \\
        \midrule
        $A$ & $8\to7$ & $37\to38$ & $5\to5$ & 50 \\
        $B$ & $2\to2$ & $33\to32$ & $15\to16$ & 50 \\
        \midrule
        Total & $10\to9$ & $70\to70$ & $20\to21$ & 100 \\
        \bottomrule
    \end{tabular}
    \caption{\textbf{Example of a partial MI update.} Counts before and after removing one negative
    event from an $A$ pixel and inserting one positive event at a $B$ pixel. Each arrow shows the old
    and new count. The number of scoring pixels and gradient marginals remain fixed.}
    \label{tab:supp-partial-example}
\end{table}

\paragraph{Numerical example.}
Table~\ref{tab:supp-partial-example} illustrates $N=100$ scoring pixels and two gradient labels.
The last negative event at one $A$ pixel leaves the FIFO, changing its state from $-1$ to $0$;
a positive event arrives at an empty $B$ pixel, changing its state from $0$ to $+1$.
The gradient marginals remain $(50,50)$, while event marginals change from $(10,70,20)$ to $(9,70,21)$.
The maintained sums change by $\Delta S_{GH}=1.254591$ and $\Delta S_H=1.110148$, giving
$\Delta I=0.0014444$ bits. Direct full-histogram evaluation gives the same change,
from 0.0672013 to 0.0686457 bits. This is an illustrative count example rather than an accuracy measurement.

\paragraph{Cost and rebuilds.}
For the default fixed-count FIFO, one replacement affects at most two pixel states per candidate.
With $C=11$ transformation hypotheses, this takes $O(C)$ histogram work between accepted pose changes,
independent of patch area, buffer length, and the number of histogram bins.
After an accepted translation or rotation, MITE resets the affected candidate event histograms and replays the
retained buffer because pixel correspondences have changed. Changed reference orientations also
require updated gradient labels and marginals. The constant-work partial update applies between these
rebuilds; rebuild work remains part of the tracker runtime. It's important to note that on translation, not all nine candidates locations need to be rebuilt. For example, consider an update that accepts the shift $(1, 0, 0) \in \mathcal{D}$. In this case, six of the nine translation-grid histograms can be reused. 

\section{Alternative Mutual Information Estimation}
\label{sec:supp-continuous-mi}

The main MITE formulation estimates mutual information (MI) after quantizing the two image-gradient components
into discrete bins. Here, we describe an alternative formulation that retains the full gradient values.
For a candidate transformation $T$, let $G_T=g(T(X))\in\mathbb{R}^2$ denote the continuous image-gradient vector
at a sampled location $X$, and let $H\in\{-1,0,1\}$ denote the corresponding event feature. As in the main paper,
these event features represent negative events, the absence of an event, and positive events, respectively.

\paragraph{Continuous objective.}
Since $G_T$ is continuous and $H$ is discrete, their MI can be expanded using differential entropy. Let $f(G)$ be the differential entropy of a continuous gradient random variable $G$. Then we have
\begin{align}
    I(G_T;H) &= f(G_T)-f(G_T\mid H), \label{eq:supp-continuous-mi}\\
    f(G_T\mid H) &= \sum_{e\in\{-1,0,1\}} f(G_T\mid H=e) \Pr(H=e),
    \label{eq:supp-conditional-entropy}
\end{align}
where Eq.~(\ref{eq:supp-continuous-mi}) expands mutual information as the difference between a differential entropy and a conditional differential entropy, and Eq.~(\ref{eq:supp-conditional-entropy}) gives the definition of the conditional entropy as an expectation of entropies conditional on specific values of another variable.
(See~\cite{cover2006elements} for details.) Thus, the conditional term measures the
dispersion of the gradient vectors within each event-feature class.

If the marginal gradient distribution is approximately unchanged across the local candidate transformations,
$f(G_T)$ can be treated as approximately constant. Under this assumption, the transformation search reduces to
\begin{equation}
    T^* \approx \underset{T\in\mathcal{T}}{\arg\min}\;
    \sum_{e\in\{-1,0,1\}} f(G_T\mid H=e)\,\Pr(H=e),
    \label{eq:supp-conditional-search}
\end{equation}
where $\mathcal{T}$ is the candidate set evaluated at the current update. This simplification is an
approximation: if a transformation changes the sampled gradient distribution, the marginal term must also
be retained when estimating the full MI in Eq.~\eqref{eq:supp-continuous-mi}.

\paragraph{Differential entropy estimation.}
We estimate the differential entropies using the Kozachenko--Leonenko nearest-neighbor
estimator~\cite{kozachenko1987sample}. For each event-feature value $e$, the estimator operates on the
corresponding two-dimensional gradient samples, without assigning them to gradient bins. The estimated
conditional entropies are then weighted by the empirical event class probabilities in
Eq.~\eqref{eq:supp-conditional-entropy}.

Retaining full-precision gradients avoids information loss from quantization, but does not by itself
guarantee a more accurate finite-sample MI estimate or better tracking. MITE uses the binned estimator
as its default formulation.

\section{Sobel Gradient Filter}
\label{sec:supp-sobel}

MITE computes the reference gradients from the intensity image using the unscaled
$3\times3$ Sobel filter
\begin{equation}
    K_x=\begin{bmatrix}-1&0&1\\-2&0&2\\-1&0&1\end{bmatrix},
    \qquad K_y=K_x^{\mathsf T}.
    \label{eq:supp-sobel}
\end{equation}
The gradients are computed in double precision before the fixed Cartesian quantization described
in Sec.~\ref{sec:supp-binning}. We apply the Sobel filter both at initialization and when
rebuilding scaled reference templates.

\paragraph{Filter sizes.}
We compare OpenCV Sobel filter sizes $1,3,5,7$. Size 1 uses the central difference $[-1,0,1]$,
with $1\times3$ horizontal and $3\times1$ vertical filters and no perpendicular smoothing.
Sizes 3, 5, and 7 use $3\times3$, $5\times5$, and $7\times7$ filters, respectively.
We use their outputs without rescaling.

\begin{figure}[h!]
    \centering
    \includegraphics[width=\linewidth]{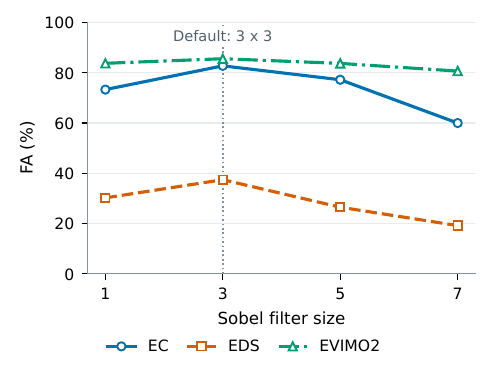}
    \caption{\textbf{Sobel filter size.} FA for four filter sizes using their outputs without rescaling.
    Size 1 denotes central differences. Scores average error thresholds 1--31 pixels using the
    main paper's evaluation. The dotted line marks the $3\times3$ default.}
    \label{fig:supp-sobel}
\end{figure}

\paragraph{Protocol and results.}
We evaluate all four filters on 15 sequences and 615 GT tracks. We keep the $51\times51$ patch,
$8\times8$ gradient bins, 191-event buffer, rigid motion search, and 2\% update bias fixed.
We use the main paper's evaluation and score predictions only while they are available, without
adding an initial ground-truth position. We average all-track FA over error thresholds from 1 to
31 pixels, then equally over sequences within each dataset.
Figure~\ref{fig:supp-sobel} shows that the default $3\times3$ filter achieves the highest FA on
all three datasets: 82.74\% on EC, 37.43\% on EDS, and 85.58\% on EVIMO2.
Averaging the three dataset scores gives 68.58\% FA for size 3, compared with 62.42\% for size 1,
62.47\% for size 5, and 53.27\% for size 7. We therefore retain the $3\times3$ Sobel filter.

\section{Effect of the 2\% Update Gate}
\label{sec:supp-update-gate}

The update gate decides whether a score improvement is large enough to move or rotate the tracker.
With the default 2\% gate, a candidate's MI score must be more than 2\% higher than the current score.
We compare this with a 0\% gate, which accepts any increase greater than $10^{-6}$.
The same minimum increase of $10^{-6}$ also applies with the 2\% gate.

Both settings use a $51\times51$ patch, a 191-event buffer, eight bins per gradient component,
and translation and rotation search without scaling. We evaluate all 15 sequences and 615 GT tracks
using the main paper's evaluation. FA averages thresholds from 1 to 31 pixels and sequences equally
within each dataset; the overall mean gives each dataset equal weight.

\par\medskip
\noindent\begin{minipage}{\linewidth}
    \captionsetup{type=table}
    \centering
    \small
    \setlength{\tabcolsep}{3.5pt}
    \begin{tabular}{lrrrr}
        \toprule
        Update gate & EC & EDS & EVIMO2 & Mean \\
        \midrule
        2\% (default) & 82.74 & 37.43 & 85.58 & 68.58 \\
        0\% & 81.67 & 39.47 & 85.35 & 68.83 \\
        \bottomrule
    \end{tabular}
    \caption{\textbf{Effect of the update gate.} FA (\%) on 15 sequences and 615 tracks. Both settings use the same fixed-size patch. Mean gives each dataset equal weight. While 0\% gate is slightly more accurate it is also approximately 2.5 times slower}
    \label{tab:supp-update-gate}
\end{minipage}
\par\medskip

Removing the 2\% gate raises mean FA from 68.58\% to 68.83\%. EDS improves from 37.43\% to 39.47\%, while EC and EVIMO2 decrease (\cref{tab:supp-update-gate}). The gate's effect therefore depends on the dataset and is inconsistent. More importantly, the 0\% gate also runs approximately 2.5 times slower since it entails many more updates. For these reasons we retain the 2\% setting as the common configuration used for the main comparison.

\section{Tracking with Scale Changes}
\label{sec:supp-scale}

Scaling allows the reference patch to grow or shrink during tracking. Alongside translation and
rotation, the tracker tests one larger and one smaller version of the patch. The event region follows
the patch as its size changes. The total scale is restricted to between 0.5 and 2 times its initial size. We use these bounds to limit interpolation artifacts in the reference gradients when rescaling the initial patch without a new grayscale frame.

We tested four nonzero scale steps, with enlargement factors between 1.004915 and 1.04.
We select the setting with the highest average FA across EC, EDS, and EVIMO2 on these evaluated
sequences. Its factor is $a=(26/25)^{1/8}\approx1.004915$.
Each scale proposal multiplies the current patch size by $a$ or divides it by $a$, changing the side
length by approximately 0.49\% per step. Both the scaling and fixed-size configurations retain the
2\% update gate and use the same default parameter values and evaluation described above.

\par\medskip
\noindent\begin{minipage}{\linewidth}
    \captionsetup{type=table}
    \centering
    \small
    \setlength{\tabcolsep}{3.5pt}
    \begin{tabular}{lrrrr}
        \toprule
        Scaling & EC & EDS & EVIMO2 & Mean \\
        \midrule
        Off (default) & 82.74 & 37.43 & 85.58 & 68.58 \\
        On (best step) & 80.75 & 40.82 & 84.02 & 68.53 \\
        \bottomrule
    \end{tabular}
    \caption{\textbf{Tracking with scale changes.} FA (\%) with scaling off and with the best tested scale step, factor 1.004915. Both settings retain the 2\% update gate.}
    \label{tab:supp-scale}
\end{minipage}
\par\medskip

The best tested scaling step reaches 68.53\% mean FA, compared with 68.58\% without scaling
(\cref{tab:supp-scale}). Scaling improves EDS from 37.43\% to 40.82\%, but reduces EC from 82.74\% to 80.75\% and EVIMO2 from 85.58\% to 84.02\%.
We therefore leave scaling disabled in the main comparison.

\section{Datasets and Track Distribution}
\label{sec:supp-datasets}

Table~\ref{tab:data} summarizes the evaluation population across the three datasets: 15 sequences
and 615 ground-truth tracks in total. The EVIMO2 subset retains the tracks with an available image
for fusion-based initialization. EC and EDS inputs are rectified, whereas EVIMO2 uses native
Samsung event-camera coordinates.

\begin{table}[htbp]
    \centering
    \small
    \setlength{\tabcolsep}{5pt}
    \begin{tabular}{lrrr}
        \toprule
        Dataset & Sequences & GT tracks & Event resolution \\
        \midrule
        EC & 5 & 78 & $240\times180$ \\
        EDS & 4 & 79 & $640\times480$ \\
        EVIMO2 subset & 6 & 458 & $640\times480$ \\
        \midrule
        Total & 15 & 615 & --- \\
        \bottomrule
    \end{tabular}
    \caption{\textbf{Dataset breakdown.} Sequence counts, ground-truth tracks, and event-sensor resolutions for the evaluated subsets.}
    \label{tab:data}
\end{table}

\section{Tracking Accuracy Across Distance Thresholds}
\label{sec:supp-thresholds}

\begin{figure*}[t]
    \centering
    \begin{subfigure}[b]{0.32\textwidth}
        \centering
        \includegraphics[width=\linewidth]{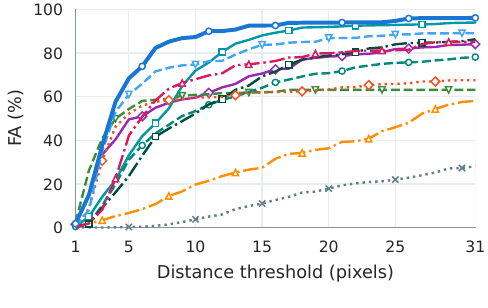}
        \caption{EC}
        \label{fig:supp-thresholds-ec}
    \end{subfigure}\hfill
    \begin{subfigure}[b]{0.32\textwidth}
        \centering
        \includegraphics[width=\linewidth]{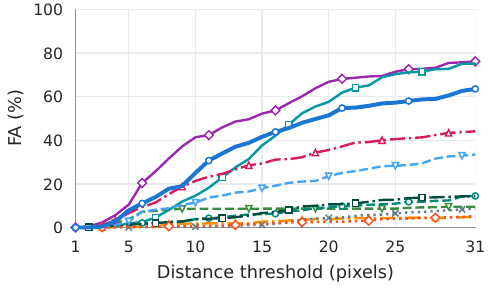}
        \caption{EDS}
        \label{fig:supp-thresholds-eds}
    \end{subfigure}\hfill
    \begin{subfigure}[b]{0.32\textwidth}
        \centering
        \includegraphics[width=\linewidth]{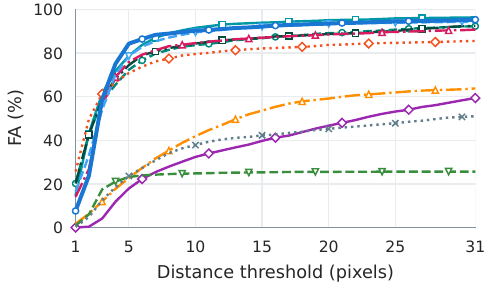}
        \caption{EVIMO2}
        \label{fig:supp-thresholds-evimo2}
    \end{subfigure}

    \includegraphics[width=\textwidth]{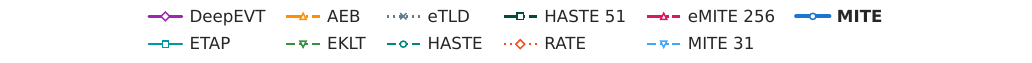}
    \caption{\textbf{Tracking accuracy across distance thresholds.} FA versus allowed Euclidean tracking
    error for all 11 comparison methods. Each dataset averages its sequences equally: five for EC,
    four for EDS, and six for the evaluated EVIMO2 subset.}
    \label{fig:supp-thresholds}
\end{figure*}

Figure~\ref{fig:supp-thresholds} plots feature age (FA) against the allowed Euclidean tracking error
from 1 to 31 pixels for all 11 methods on EC, EDS, and EVIMO2. FA includes zero-age tracks and weights
sequences equally within each dataset. Averaging each curve over the 31 thresholds recovers the dataset
FA in the main table.

\section{Event Buffer Size}
\label{sec:supp-event-buffer}

MITE maintains a first-in, first-out buffer of the $K$ most recent events admitted within the estimated
feature region. Once the buffer is full, each newly admitted event replaces the oldest event.
The capacity $K$ controls how much event history contributes to the matching objective. A smaller buffer
contains fewer event observations, while a larger buffer can retain evidence from earlier feature poses.
Since the local event rate varies, a fixed event count corresponds to different temporal spans across
features and sequences.

We vary $K\in\{64,96,128,191,256,384,512\}$ while keeping the $51\times51$ patch, eight bins per gradient
component, and 2\% update bias fixed. The sweep covers all 15 evaluated sequences. These archived runs
use the full ground-truth lifetime and hold the final predicted position after a prediction ends.
We denote their all-track feature age by $\mathrm{FA}_{\mathrm{hold}}$, averaged over the 1--31 pixel
thresholds and then equally over sequences within each dataset.

\begin{figure}[t]
    \centering
    \includegraphics[width=\linewidth]{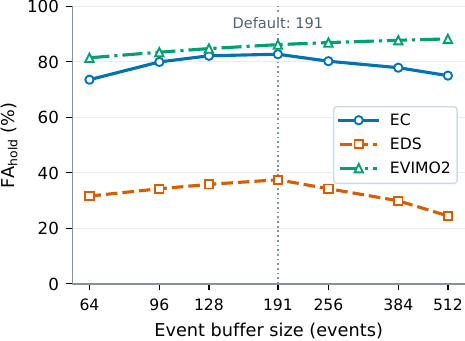}
    \caption{\textbf{Event-buffer-size sensitivity.} Archived all-track feature age
    $\mathrm{FA}_{\mathrm{hold}}$ versus FIFO capacity on EC, EDS, and EVIMO2. The dotted line marks
    the 191-event default. Scores use full ground-truth lifetimes with final-state holding.}
    \label{fig:supp-event-buffer}
\end{figure}

Figure~\ref{fig:supp-event-buffer} shows that the best buffer size depends on the dataset.
EC and EDS peak at the default $K=191$, reaching 82.75\% and 37.50\%
$\mathrm{FA}_{\mathrm{hold}}$, respectively. EVIMO2 improves through the largest tested capacity,
$K=512$, reaching 88.26\%, compared with 86.20\% at $K=191$. Thus, increasing the retained event history
does not improve every dataset. We retain the common 191-event default rather than selecting a separate
buffer size for each dataset.

\section{Per-Track Error Over Time}
\label{sec:supp-track-errors}

To inspect individual trajectories, we plot the Euclidean distance between each saved prediction
and its ground-truth (GT) position,
\begin{equation}
    e_i(t)=\left\|\hat{\mathbf p}_i(t)-\mathbf p_i^{\mathrm{GT}}(t)\right\|_2.
    \label{eq:supp-track-error}
\end{equation}
We apply the same per-file clock offsets as the main evaluation and linearly interpolate predictions
at GT timestamps within their available coverage. The horizontal axis measures seconds since the
GT track starts. Endpoint dots mark the final plotted samples; subsequent errors are undefined.
The plots retain the initial error sample and continue through threshold crossings while saved
predictions remain available.

\begin{figure*}[tbp]
    \centering
    \includegraphics[width=\textwidth]{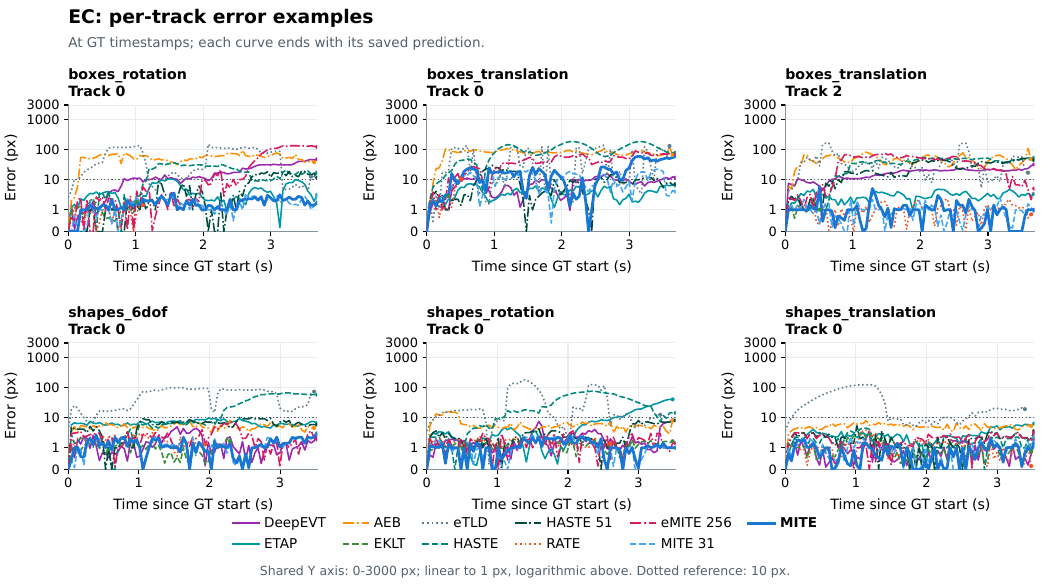}
    \caption{\textbf{Per-track error on EC.} Six tracks spanning all five videos, including the longest
    GT trajectory in every video. Each panel identifies its video and track ID.
    Endpoint dots mark the final available samples. All three datasets share the same vertical limits
    and ticks, with a linear scale from 0 to 1 pixel and logarithmic scale above; the dotted line marks
    10 pixels.}
    \label{fig:supp-track-errors-ec}
\end{figure*}

\begin{figure*}[tbp]
    \centering
    \includegraphics[width=\textwidth]{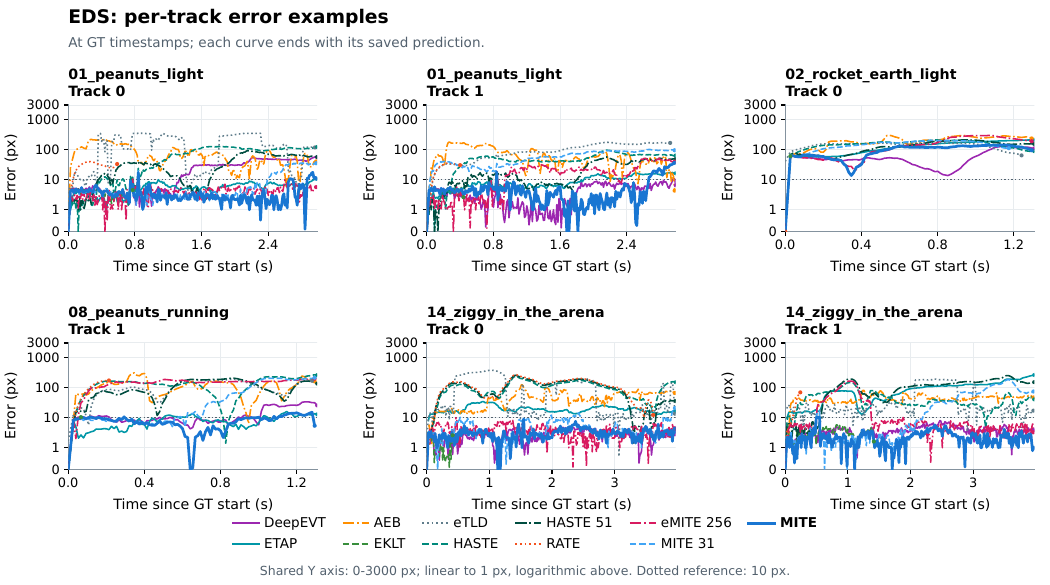}
    \caption{\textbf{Per-track error on EDS.} Six tracks spanning all four videos, including the longest
    GT trajectory in every video, using the same alignment, interpolation, endpoint markers, and vertical
    scale as Fig.~\ref{fig:supp-track-errors-ec}. All 11 methods are evaluated on the same track
    within each panel.}
    \label{fig:supp-track-errors-eds}
\end{figure*}

\begin{figure*}[tbp]
    \centering
    \includegraphics[width=\textwidth]{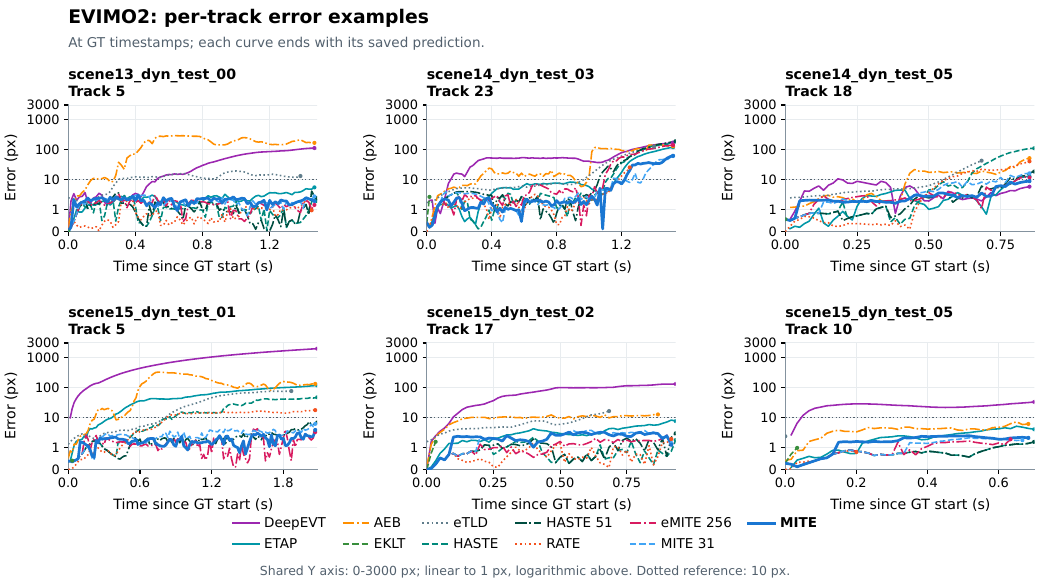}
    \caption{\textbf{Per-track error on EVIMO2.} Distance to GT for the longest retained GT
    trajectory in each of the six videos. Panel titles omit the shared final sequence suffix
    \texttt{\_000000}. Alignment, interpolation, endpoint markers, and the vertical scale follow
    Fig.~\ref{fig:supp-track-errors-ec}.}
    \label{fig:supp-track-errors-evimo2}
\end{figure*}

Figures~\ref{fig:supp-track-errors-ec}--\ref{fig:supp-track-errors-evimo2} each show six distinct tracks
in the same $3\times2$ layout. Every evaluated video is represented by its longest GT trajectory.
For datasets with fewer than six videos, we add tracks in rounds across videos: each round considers
the next-longest trajectory per video, ordered by decreasing GT duration until six panels are filled.
Ties are resolved by video name and track ID, independently of method errors.
Each panel compares all 11 methods in the main
table. The vertical axis is linear up to 1 pixel and logarithmic above 1 pixel to show both small
errors and large deviations. All panels use identical vertical limits and ticks across the three
datasets, with a shared range covering every plotted error. The dotted 10-pixel line is a visual reference;
the aggregate evaluation
averages feature age over thresholds from 1 to 31 pixels. These examples expose both gradual drift
and abrupt error increases, while early endpoints indicate limited prediction coverage.

\end{document}